\documentclass[10pt,twocolumn,letterpaper]{article}

\usepackage[pagenumbers]{cvpr}
\usepackage{float}      %
\usepackage{microtype}

\renewcommand{\paragraph}[1]{\vspace{.5em}\noindent\textbf{#1}}

\usepackage{xspace}
\usepackage{multirow}
\usepackage{booktabs}
\usepackage{longtable}

\usepackage{array}
\usepackage{colortbl}
\definecolor{palBlue}{HTML}{74A9C5}
\definecolor{palMint}{HTML}{C2E5CF}
\definecolor{palSand}{HTML}{EDDDAB}
\definecolor{palBlueInk}{HTML}{4B82A0}
\definecolor{palMintInk}{HTML}{5D9B78}
\definecolor{palSandInk}{HTML}{B8963E}
\definecolor{palCoral}{HTML}{F2B8AE}

\newcommand{\bench}{PingParty\xspace}
\newcommand{\cmark}{\cellcolor{palMint!45}\ensuremath{\checkmark}}
\newcommand{\xmark}{\cellcolor{palCoral!40}\ensuremath{\times}}

\newcommand{\tablefont}{\scriptsize}

\newcommand{\nModels}{seven}
\newcommand{\nPlatformerEpisodes}{12{,}555}
\newcommand{\nRaidEncounters}{625}

\newcommand{\jevBestRate}{8.9\%}
\newcommand{\jevTopTokenShare}{76--79\%}

\newcommand{\nTwoRate}{48\%}
\newcommand{\nThreeRate}{37\%}
\newcommand{\nFourRate}{30\%}

\newcommand{\wowTwentyFiveOpenFixed}{13 of 20}
\newcommand{\wowTwentyFiveOpenRealtime}{0 of 20}

\newcommand{\prepTwentyFiveConsensus}{0/8}

\newcommand{\ceilingRate}{57.0\%}

\definecolor{cvprblue}{rgb}{0.21,0.49,0.74}
\usepackage[pagebackref,breaklinks,colorlinks,allcolors=cvprblue]{hyperref}

\def\confName{CVPR}
\def\confYear{2027}

\title{PingParty: Real-Time Coordination of Embodied Agent Teams}

\author{%
\begin{tabular}{c}
Yunwei Jiang\textsuperscript{1,6}, Fanrui Zhang\textsuperscript{2,6}, Kang He\textsuperscript{3,6},\\
Zizhen Li\textsuperscript{4,6}, Jianwen Sun\textsuperscript{4,6}, Yukang Feng\textsuperscript{4,6},\\
Yufei Zheng\textsuperscript{2,6}, Hongyi Xin\textsuperscript{1,*}, Kaipeng Zhang\textsuperscript{5,6,\textdagger}\\[0.5em]
{\small \textsuperscript{1}Shanghai Jiao Tong University, China}\quad
{\small \textsuperscript{2}University of Science and Technology of China, China}\\
{\small \textsuperscript{3}Wuhan University, China\quad \textsuperscript{4}Nankai University, China\quad \textsuperscript{5}Shanda AI Research Tokyo (Alaya Lab)}\\
{\small \textsuperscript{6}Shanghai Innovation Institute, China}\\[0.3em]
{\footnotesize Corresponding authors: \textsuperscript{*}Hongyi Xin (\href{mailto:hongyi.xin@sjtu.edu.cn}{\texttt{hongyi.xin@sjtu.edu.cn}}); \textsuperscript{\textdagger}Kaipeng Zhang.}
\end{tabular}%
}
\hypersetup{pdfauthor={Yunwei Jiang, Fanrui Zhang, Kang He, Zizhen Li, Jianwen Sun, Yukang Feng, Yufei Zheng, Hongyi Xin, Kaipeng Zhang}}

\hypersetup{pdftitle={PingParty: Real-Time Coordination of Embodied Agent Teams}}
\begin{document}
\maketitle
\begin{abstract}
Embodied foundation-model teams are mostly evaluated in worlds that pause while agents think,
isolating paused task capability while hiding the physical cost of deliberation and communication.
For real-time tasks,
teams must act in small time frames while agents still share private observations about the environment,
creating a speed--expressiveness tension seldom covered by existing benchmarks.
Our work aims to fill this gap.
Here we introduce \bench{}, a benchmark that tests the behavior for collaborative tasks when the world keeps running while multiple agents decide,
where the action of an agent is based on an expired world state due to its own decision latency.
In both a 120\,Hz 2--4 player puzzle \emph{Platformer} game and a 1\,Hz role-specialized \emph{World of Warcraft} with 10- and 25-player \emph{Raids},
we observe moderate clearance and kill rates under a fixed decision--action delay,
where the world pauses while agents think and applies actions a fixed interval later.
These rates drop significantly,
however, when actions are applied in real time,
as slow decisions miss physical windows and act on expired world states.
Across \nModels{} open-weight models, \nPlatformerEpisodes{} Platformer episodes, and 665 Raid encounters,
LLM (generative chat) and Jev-LLM (candidate scoring, no reasoning) modes on shared weights trade capability for speed.
LLM modes outperform Jev-LLM modes when the world waits for each decision,
while Jev-LLM modes, albeit less capable when paused and limited to preset messages, respond faster and overtake LLM chat in loosely coupled real-time 10-player Raids,
yet all modes collapse in tightly coupled real-time Platformer and 25-player Raids.
Our benchmarks demonstrate that decision latency in a continuously running world is a major obstacle towards real-time collaborations between agents and also serve as a test bench for multi-agent collaboration.

\end{abstract}

\section{Introduction}
\label{sec:intro}

Interactive video games provide a controlled simulation testbed for embodied intelligence, offering continuous physics, partial observability, and reproducible multi-body dynamics without robot hardware fragility or reset cost~\cite{balrog,orak,gameworld,omnigamearena,videogamebench}.
Deploying foundation models as \emph{embodied teams}, where each agent controls its own body in a shared evolving world~\cite{partnr,coela,cots,roco}, turns single-agent inference latency~\cite{vlalagbench,rtc,smolvla,groot} into a multi-agent synchronization problem.
In an unpaused world, every millisecond spent reasoning or composing a message is world time elapsed, forcing teams to balance multi-step planning and private-clue sharing~\cite{hanabi,observeshare} against rapid action within transient windows.
Task coupling governs where teams can operate along this trade-off, from tightly coupled tasks requiring simultaneous force or cross-room clue synthesis to loosely coupled operations executing specialized roles under a shared plan.

\begin{figure*}[t]
\centering
\includegraphics[width=\textwidth]{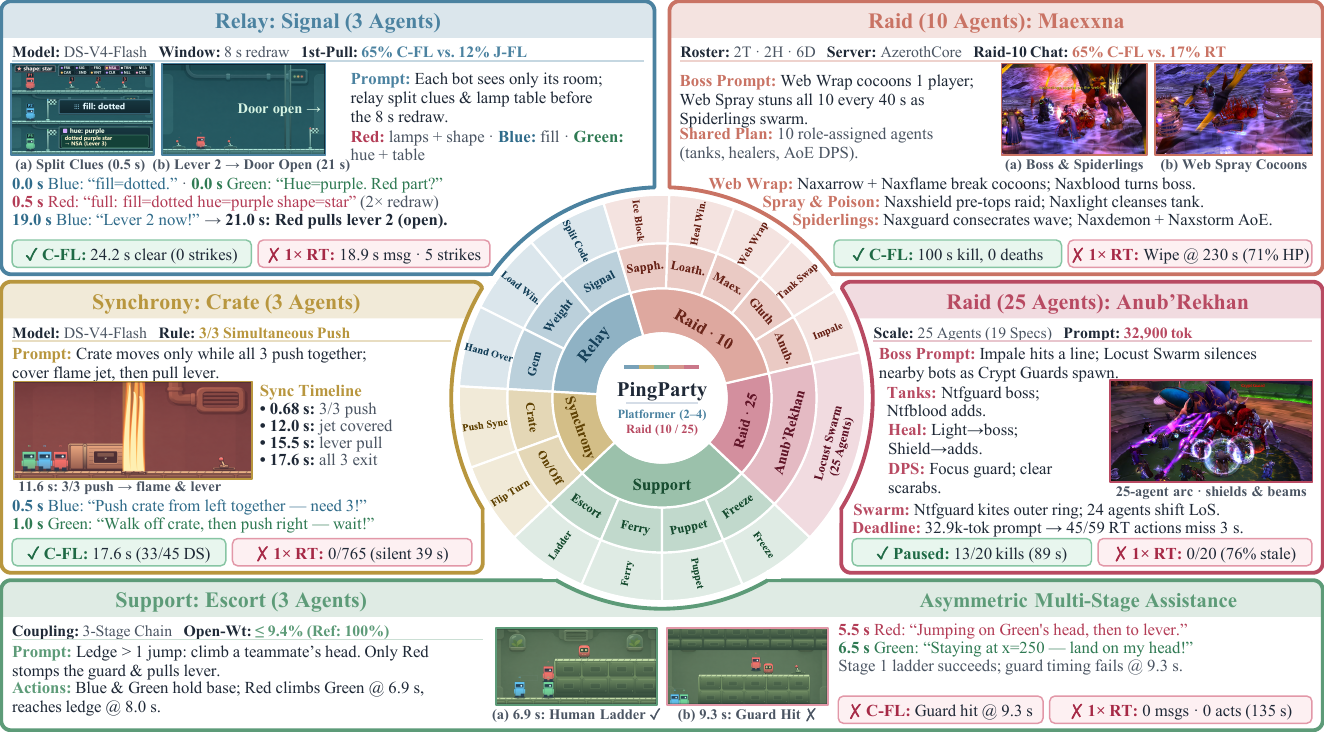}
\caption{\textbf{Overview of \bench{}.} Spanning tightly coupled Platformer and loosely coupled Raid worlds, each card pairs a rendered episode with its prompt, messages or shared plan, and paused versus $1\times$ live outcome across \emph{signal}, \emph{crate}, \emph{escort}, Maexxna, and Anub'Rekhan.}
\label{fig:teaser}
\end{figure*}

Existing benchmarks fragment these requirements across isolated settings, leaving real-time team failures confounded (\cref{tab:compare}, \cref{sec:related-work}).
Mainstream embodied and game cooperation benchmarks freeze the world or step in discrete turns while agents think~\cite{balrog,vsbench,coela,partnr,collabovercooked,agentworld}, measuring a paused capability anchor where deliberation and messaging carry zero physical cost.
Recent live-clock benchmarks price in latency mainly for solo agents~\cite{worldwontwait,realtimebench,gymanythingrt,lolplay}, whereas the few multi-agent studies examine small fixed teams within one coupling regime~\cite{gptnt,roar,tickingcollab}.
Even under a live clock, fixing one decision interface or changing weights across settings hides why teams degrade, confounding missed physical windows, restricted channel expressiveness, and concurrent multi-agent serving load on shared replicas.

To close these gaps, we introduce \bench{}, a two-world benchmark that removes the pause across opposite ends of the coupling spectrum (\cref{fig:teaser}).
At the tightly coupled end, we build \textbf{Platformer} from scratch to avoid pretraining contamination: a 120\,Hz physics game of nine mechanisms across \emph{relay}, \emph{synchrony}, and multi-stage \emph{support}, instantiated in 135 geometry-matched levels for two to four agents with replay-verified solvability and cooperation probes.
At the loosely coupled end, we engineer \textbf{Raid} on a production \emph{World of Warcraft} AzerothCore server~\cite{azerothcore} with standardized pre-pull snapshots and per-second lockstep control over 13 command types, scaling massively multiplayer online (MMO) evaluation from solo play~\cite{agentwow} to 10- and 25-agent squads across 19 specializations against five Naxxramas bosses.
Both worlds render full visual gameplay (\cref{fig:teaser}) for downstream perceptual studies~\cite{vlalagbench,lolplay} while exposing structured state here to measure synchronization, deliberation, and communication without confounding low-level visual perception or rendering errors.
\begin{table}[t]
\centering
\tablefont
\setlength{\tabcolsep}{2.4pt}
\caption{\textbf{Comparison with related benchmarks.} \emph{RT}: live real-time clock. \emph{Chan.}: ablates message-channel expressiveness on a fixed team. \emph{Abl.}: crosses interface and reasoning on fixed weights. \emph{Coupling}: physical dependency across teammates.}
\label{tab:compare}
\begin{tabular}{@{}lcccccc@{}}
\hline
 & & \multicolumn{2}{c}{Clock} & & & \\
\cline{3-4}
Benchmark & Agents & Paused & RT & Chan. & Abl. & Coupling \\
\hline
BALROG~\cite{balrog} & 1 & \cmark & \xmark & \xmark & \xmark & -- \\
The World Won't Wait~\cite{worldwontwait} & 1 & \cmark & \cmark & \xmark & \xmark & -- \\
CoELA~\cite{coela} & 2 & \cmark & \xmark & \cmark & \xmark & loose \\
PARTNR~\cite{partnr} & 2 & \cmark & \xmark & \xmark & \xmark & mixed \\
Collab-Overcooked~\cite{collabovercooked} & 2 & \cmark & \xmark & \xmark & \xmark & tight \\
GPTNT~\cite{gptnt} & 2 & \cmark & \cmark & \xmark & \xmark & tight \\
ROAR~\cite{roar} & 4 & \cmark & \cmark & \xmark & \xmark & loose \\
TickingCollabBench~\cite{tickingcollab} & 2--8 & \cmark & \cmark & \xmark & \xmark & loose \\
AgentWorld~\cite{agentworld} & 3--20 & \cmark & \xmark & \cmark & \xmark & loose \\
\hline
\textbf{\bench{} (ours)} & \textbf{2--25} & \cmark & \cmark & \cmark & \cmark & \textbf{tight \& loose} \\
\hline
\end{tabular}
\end{table}
\begin{figure}[!t]
\centering
\includegraphics[width=\columnwidth]{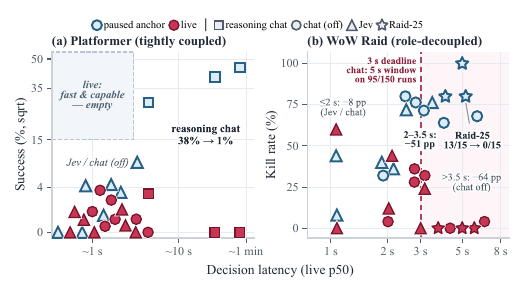}
\caption{\textbf{Capability versus live decision latency.} Each configuration sits at its 50th-percentile (p50) live latency, comparing its paused anchor (light blue) against $1\times$ live play (red), with per-model bars in \cref{fig:clock}. \textbf{(a)}~Platformer ($^r$ marks reasoning), shading the empty \emph{fast \& capable} live region. \textbf{(b)}~Raid across 10-agent cells and boss-solving 25-agent stars against the 3\,s gate (5\,s on 95/150 chat runs, drop in percentage points, pp) at 1\,s lockstep.}
\label{fig:plane}
\end{figure}%

On fixed tasks and identical weights, our protocol maps each configuration by its live decision latency (\cref{fig:plane}): a paused fixed-latency clock (\textbf{FL}) anchors capability when the world waits, an unpaused live clock (\textbf{RT}) measures what survives continuous physics, and their difference isolates real-time cost.
To shift identical weights from latency-tolerant deliberation toward real-time responsiveness, two speed levers disable explicit reasoning and replace free-text chat with Jev, a non-generative interface scoring candidate actions and fixed-vocabulary tokens in a single forward pass per question.
Platformer pairs these levers with matched vocabulary ablations and first-pull scoring on identical observations, while Raid compares a compact Jev control stack against full-state chat under shared role plans and staleness gates.

Evaluating \nModels{} open-weight models across \nPlatformerEpisodes{} Platformer episodes and 665 scored Raid encounters uncovers three regularities (\cref{fig:plane}).
In tightly coupled Platformer (\cref{fig:plane}a), deliberation unlocks capability at multi-second latency yet collapses live, enforcing a \emph{think-or-react} trade-off: live play drops reasoning chat from 38\% to 1\% and wipes out simultaneous crate pushing, while non-reasoning modes stay near zero once multi-step planning is lost, leaving no single-channel mode both responsive and capable.
Accelerating inference via the speed levers exposes a \emph{fast-or-expressive} trade-off where low latency pays off selectively without open-ended expression: fixed tokens reduce split-clue decoding in Platformer toward chance, whereas in role-decoupled Raid without in-combat messaging (\cref{fig:plane}b), the compact Jev stack stays within the 3\,s staleness gate to halve real-time loss and overtake live chat even when slower chat models receive a looser staleness window.
Growing the squad imposes \emph{coupling-governed scaling} costs, taxing constant-workload Platformer puzzles even when paused while pushing every boss-solving full-roster Raid cell past that deadline into live wipes (\cref{fig:plane}b).
Much as human players pair continuous action with brief callouts, these findings motivate dual-channel architectures~\cite{rtc,smolvla,groot,dptagent,agilethinker} combining clock-synchronized scoring over role-scoped state with on-demand asynchronous chat.

In summary, our main contributions are:
\begin{itemize}[leftmargin=*,itemsep=1pt,topsep=2pt]
  \item \textbf{Real-time coordination benchmark.} \bench{} unites a continuous-physics platformer built from scratch to avoid pretraining contamination with multi-class production MMO raids across opposite ends of task coupling.
  \item \textbf{Controlled capability--latency attribution.} Tracing fixed weights from paused anchors to live play across speed levers, Platformer ablations, and Raid replays disentangles deliberation delay, channel expressiveness, control-stack design, and concurrent serving load.
  \item \textbf{Empirical regularities of real-time coordination.} Open-weight evaluation establishes the \emph{think-or-react} collapse in tightly coupled play, shows a compact Raid stack overtakes live chat under pre-assigned roles, and reveals \emph{coupling-governed scaling} limits for dual-channel teams.
\end{itemize}

\section{Related work}
\label{sec:related-work}

\paragraph{Real-time evaluation.}
Live-clock game benchmarks, mostly for solo play, find large gaps between paused and wall-clock execution~\cite{worldwontwait,realtimebench,gymanythingrt,lolplay,videogamebench}, add a separate real-time track~\cite{gameworld}, or inject measured latency into a paused timeline~\cite{omnigamearena}, and latency similarly degrades vision-language-action (VLA) control~\cite{vlalagbench}.
Multi-agent real-time studies remain scarce: GPTNT pairs two bomb-defusing agents with asynchronous messages~\cite{gptnt}, ROAR compares centralized and decentralized shooter control without communication or thinking~\cite{roar}, and TickingCollabBench compares synchronized and asynchronous execution for 2--8 Minecraft agents~\cite{tickingcollab}.
None crosses decision interfaces, channel expressiveness, and reasoning on fixed model weights across paused and live clocks.

\paragraph{Embodied cooperation and game benchmarks.}
Language-model teams have been studied in household planning~\cite{partnr,coela,cots}, multi-arm manipulation~\cite{roco}, Minecraft~\cite{mindcraft}, and organized squads of up to nine agents~\cite{organizedteams}. Game benchmarks likewise evaluate single agents~\cite{balrog,orak}, strategic reasoning~\cite{vsbench}, and cooperation~\cite{collabovercooked,multiagentbench,alem}, with AgentWorld scaling a turn-based massively multiplayer online role-playing game (MMORPG) to 3--20 agents~\cite{agentworld}.
Because these benchmarks step in discrete turns, freeze during thinking, or issue high-level macros on time-insensitive tasks, inference latency goes largely unmeasured, unlike our 120\,Hz Platformer and live 10- and 25-agent Raids on a production WoW server previously shown solely for solo play~\cite{agentwow}.

\begin{figure*}[t]
\centering
\includegraphics[width=\textwidth]{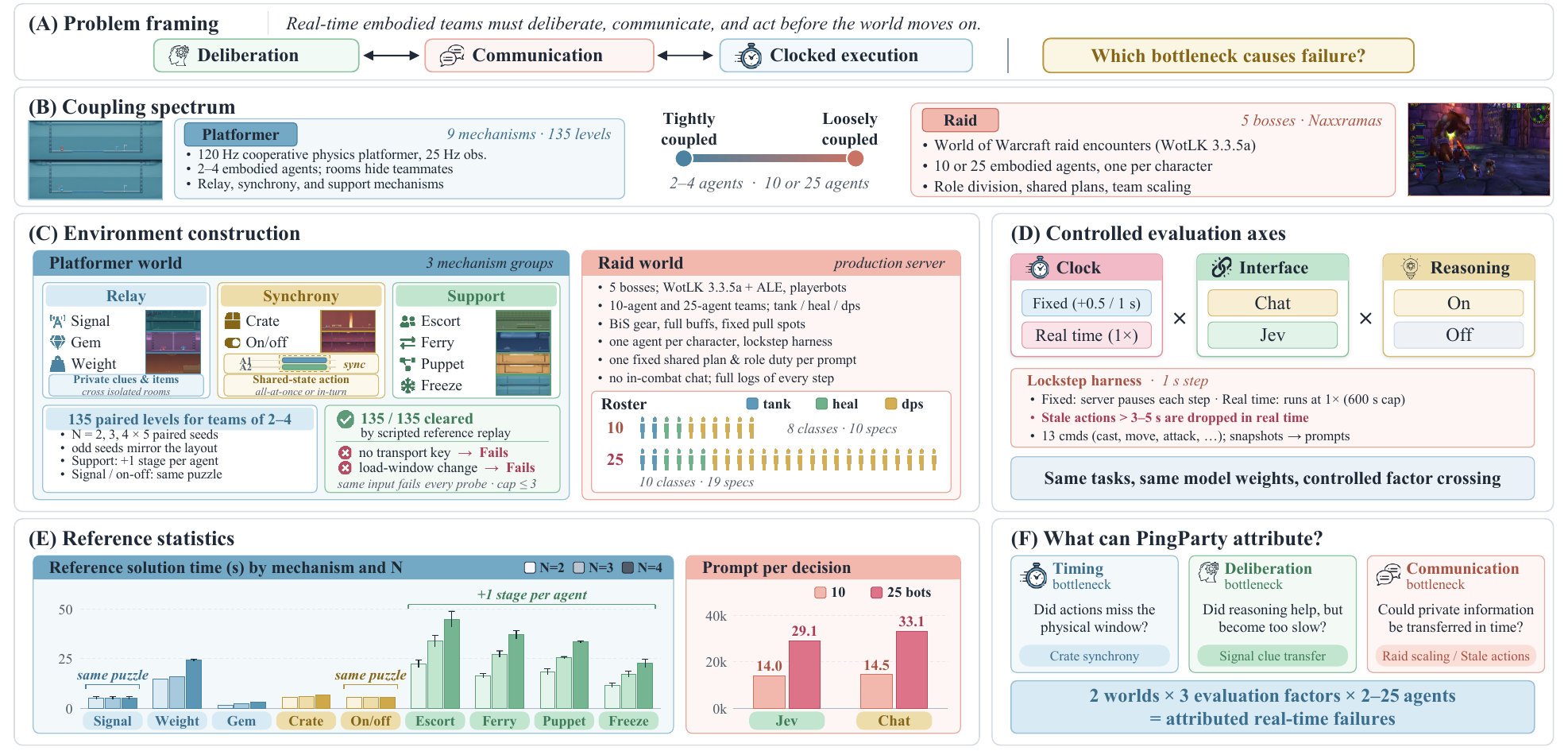}
\caption{\textbf{Overview and statistics of \bench{}.} (A) Problem framing. (B) Coupling spectrum from 2--4 Platformer agents to 10- or 25-agent raids. (C) Nine Platformer mechanisms across 135 replay-verified levels and five AzerothCore bosses. (D) Evaluation axes on fixed weights. (E) Reference clear times by mechanism and $N$, plus Raid prompt tokens. (F) Bottleneck attribution.}
\label{fig:construction}
\end{figure*}

\paragraph{Communication and coordination cost.}
Under restricted channels, shared conventions convey intent beyond literal tokens~\cite{hanabi}, yet language agents struggle to establish them zero-shot~\cite{conventiongap,zscllm} and typically compress messages under explicit communication-cost pressure~\cite{glossogen}, whereas directly sharing partner state outperforms predicting it in embodied tasks~\cite{observeshare}.
Effective team size also grows sublinearly or saturates in role-symmetric language teams~\cite{ringelmann}, failures cluster around inter-agent misalignment~\cite{mast}, and large-scale consensus has been shown mainly on binary opinions~\cite{demarzo} rather than multi-role plans under live deadlines.

\section{\bench{}}
\label{sec:benchmark}

\bench{} pairs two structured-state worlds at opposite ends of task coupling (\cref{fig:construction}A,B,F): {Platformer} requires teammates to exchange private clues, apply simultaneous force, or build multi-stage support within tight physical windows, whereas {Raid} assigns complementary combat roles under a shared plan.
We release all environments, server builds, prompts, and step-logged trajectories (see supplementary).

\subsection{Platformer: a tightly coupled physics world}
\label{sec:platformer}

\paragraph{World.}
Platformer is a cooperative continuous-physics game advancing at 120\,Hz with structured observations sampled at 25\,Hz.
Each agent controls one character via 15 key-timeline actions: moving left or right for 120, 240, or 400\,ms, jumping left, in place, or right for 240 or 400\,ms, releasing keys, interacting, or holding the current action.
Rooms partition visibility so each agent observes entities and clues strictly within its own room.

\begin{table}[t]
\centering
\tablefont
\setlength{\tabcolsep}{4pt}
\renewcommand{\arraystretch}{1.12}
\caption{\textbf{Platformer mechanisms}, grouped by the dependency they create. Reference time spans scripted solution times across five seeds and $N{=}2$--$4$ to verify level solvability.}
\label{tab:mechanisms}
\begin{tabular*}{\columnwidth}{@{}l@{\extracolsep{\fill}}>{\raggedright\arraybackslash}p{0.60\columnwidth}r@{}}
\toprule
Mechanism & Dependency between teammates & Ref.\ time (s) \\
\midrule
\rowcolor{palBlue!18}\multicolumn{3}{@{}l}{\textcolor{palBlueInk}{\textbf{Relay}}\ \ \textit{private clues or items cross rooms}} \\
Signal & Decode a door code from clues split across rooms & 4.6--5.8 \\
Weight & Carry loads that fit privately observed windows & 14.6--24.8 \\
Gem    & Hand a gem across membranes to its sole consumer & 1.3--3.5 \\
\rowcolor{palSand!30}\multicolumn{3}{@{}l}{\textcolor{palSandInk}{\textbf{Synchrony}}\ \ \textit{shared state acted on at once or in turn}} \\
Crate  & Push one crate with all agents at once & 5.7--7.1 \\
On/off & Cross bridges as the shared state flips in turn & 5.4--5.8 \\
\rowcolor{palMint!35}\multicolumn{3}{@{}l}{\textcolor{palMintInk}{\textbf{Support}}\ \ \textit{one physical assist stage per agent}} \\
Escort & Build a human ladder, one stage per agent & 20.4--49.0 \\
Ferry  & Drive and shield a ferry, one crossing per agent & 15.5--39.3 \\
Puppet & Take turns driving a teammate's platform & 17.1--34.1 \\
Freeze & Take turns freezing a pool for teammates & 10.7--24.8 \\
\bottomrule
\end{tabular*}
\end{table}

\paragraph{Mechanisms.}
Nine mechanisms span three dependency groups (\cref{tab:mechanisms}): \emph{relay} transfers split clues or items across rooms (\emph{signal}, \emph{weight}, \emph{gem}), \emph{synchrony} requires simultaneous crate pushing or turn-ordered bridge flipping (\emph{crate}, \emph{on/off}), and \emph{support} chains multi-stage human ladders, shielded ferries, or remote platform and pool control (\emph{escort}, \emph{ferry}, \emph{puppet}, \emph{freeze}).

\begin{figure*}[t]
\centering
\includegraphics[width=\textwidth]{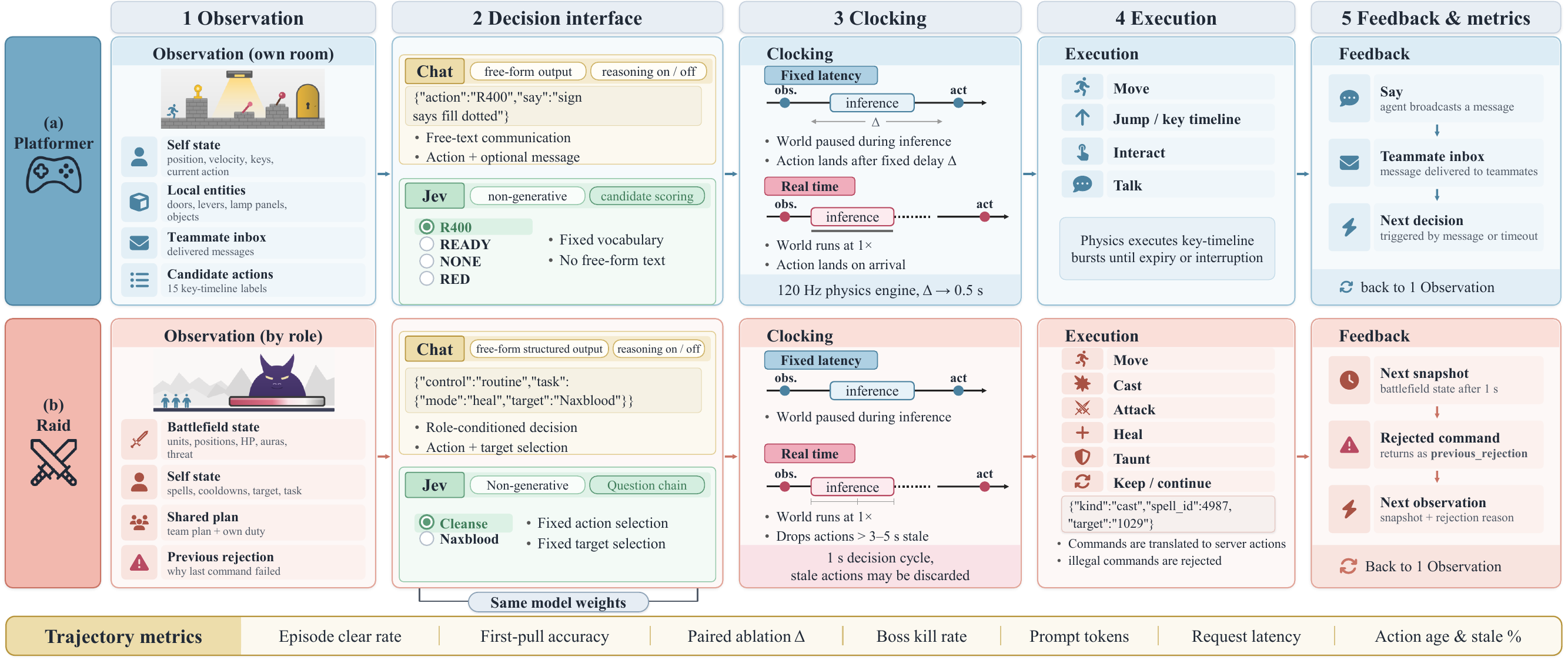}
\caption{\textbf{Real-time evaluation pipeline.} Across (a) Platformer and (b) Raid, each closed-loop turn traverses observation, chat or Jev interface, fixed-latency or $1\times$ clock gate, world execution, and state feedback on fixed weights to log outcome, latency, and action age.}
\label{fig:pipeline}
\end{figure*}

\paragraph{Paired levels and verification.}
Instantiating the nine mechanisms across $N{=}2,3,4$ agents and five seeds yields 135 paired levels preserving local geometry and timing within each seed, with odd seeds mirrored (\cref{fig:construction}C).
Total workload stays constant across $N$ in \emph{signal} and \emph{on/off}, whereas support mechanisms add one stage per added agent (\cref{fig:construction}E).
In \emph{signal}, the lever holder's room contains the code table and manual at $N{=}2$ as a solo control, whereas teammates hold them in separate rooms at $N{=}3,4$: permuting the hidden manual can make any lever uniquely correct while leaving the holder's initial observation identical, making cross-room communication strictly necessary to beat chance.
Scripted replays clear all 135 levels in 1.3--7.1\,s on fast relay and synchrony, 14.6--24.8\,s on \emph{weight}, and 10.7--49.0\,s on support (\cref{tab:mechanisms}), while removing the cooperative trigger makes identical inputs fail on every level.
Episodes cap failed attempts at three before timeout, with \emph{signal} and \emph{gem} retrying continuously until episode timeout.

\subsection{Raid: a loosely coupled production MMO}
\label{sec:raid}

\paragraph{World.}
Raid runs Naxxramas encounters on a World of Warcraft 3.3.5a AzerothCore server~\cite{azerothcore} with the playerbots~\cite{modplayerbots} and AzerothCore Lua Engine (ALE)~\cite{modale} modules under 1\,s lockstep control.
Each agent controls one character across 13 command types: unit, ground, and item casts, attack, move, face, stop actions for cast, attack, or movement, and four pet commands.
Observations list nearby units with positions, health, auras, and threat, plus local resources, cooldowns, and hazards, starting from a fixed pre-pull snapshot with best-in-slot gear and full raid buffs.
All encounters use standardized configurations to ensure reproducible evaluation.

\paragraph{Encounters and shared plan.}
Five bosses span complementary mechanics within a 600\,s limit: Anub'Rekhan tests impale lines and locust kiting, Loatheb enforces timed healing windows, Gluth requires add kiting and tank swaps, Maexxna pairs web wraps with spider adds, and Sapphiron demands 3D sheltering behind ice blocks.
The 10-agent roster spans eight classes and 10 specializations across two tanks, two healers, and six damage dealers, scaling to 10 classes and 19 specializations at 25 agents (\cref{fig:construction}C).
Both interfaces follow one shared tactical plan without live messaging to isolate combat execution: in autonomous pre-pull negotiation pilots with a proprietary model (GPT-6-luna), 10 agents converged in 11 proposals, whereas 25 agents exchanged 25--36 proposals over up to 3{,}787 calls and 199M input tokens at \prepTwentyFiveConsensus{} consensus (supplementary).

\section{Real-time evaluation protocol}
\label{sec:protocol}

\Cref{fig:pipeline} traces each closed-loop turn from observation through interface and clock gate to metrics (\cref{fig:construction}D) across seven open-weight models serving both interfaces from identical weights: DeepSeek-V4-Flash ({DS-V4})~\cite{deepseekv4} and DeepSeek-V4.1-Flash-1017 ({DS-V4.1})~\cite{deepseekv41}, GLM-5.3-Flash ({GLM})~\cite{glm5,glm53}, Qwen3.8-Flash-Next ({Q-Flash})~\cite{qwen38next,qwen38flashnext} and Qwen3.8-27B ({Q-27B})~\cite{qwen3827b}, Qwen3.5-35B-A3B ({Q-35B})~\cite{qwen35}, and dense Gemma-4-31B-it ({Gemma})~\cite{gemma4report,gemma4} under unified protocols.

\subsection{Clocks}
\label{sec:clock}
Under the \emph{fixed-latency} clock ({FL}, the \emph{paused anchor}), the simulator pauses during model inference and applies each action and Platformer message a constant game-time interval after its source observation, set to 0.5\,s in Platformer and 1\,s in Raid.
Under the \emph{real-time} clock ({RT}, \emph{live}), the world advances continuously at $1\times$ while the model infers, holding a 0.999+ simulated-to-wall clock ratio in Raid and applying Platformer messages and actions upon arrival.
We define \emph{action age} as the elapsed game time from source observation to action application.
In Raid, real-time decisions exceeding a staleness deadline are discarded, using a 3\,s gate for all Jev cells and DS-V4 or GLM chat and a more permissive 5\,s window for Q-Flash, Q-35B, Gemma, and 20 of 25 Q-27B chat runs. Encounters abort as gameplay failures once recent actions turn predominantly stale.

\subsection{Interfaces}
\label{sec:interfaces}
The \emph{chat} interface generates a JSON object containing an action label and, in Platformer, a free-form message to teammates, with one format retry on malformed output.
The non-generative \emph{decision} interface, Jev, poses candidate actions and message tokens as forced-choice questions over a native Hypertext Transfer Protocol (HTTP) scoring endpoint hosted in SGLang~\cite{sglang}, executing the highest-scoring valid option without text decoding.
In Platformer, each decision is a single forward-pass question on identical room observations. In Raid, the larger action space becomes a short question chain selecting action type followed by spell, target, or direction, plus a target-group step at 25 agents.
Raid pairs each interface with its co-designed control stack while holding that stack strictly fixed from FL to RT: the compact Jev stack reads a projected observation of reachable spells, the nearest 26 targets, walkable server distances, and concise boss facts while sustaining movement until a new choice changes it, whereas the full-state chat stack reads the complete roster observation and shared plan and moves up to 7 yards per command.
In Platformer, Jev communicates through a generic level-agnostic vocabulary: 14 single-token values in real time covering \textsc{ready}, \textsc{wait}, \textsc{go}, \textsc{done}, \textsc{help}, four directions, four seat colors, and silence, expanding under fixed latency to three fields spanning six signals, five direction options, and five color options for 150 combinations.
To isolate channel expressiveness on identical weights, observations, and reasoning, our Platformer channel ablation restricts chat messages to this fixed vocabulary.

\begin{table}[t]
\centering
\tablefont
\setlength{\tabcolsep}{1.4pt}
\caption{\textbf{Platformer leaderboard.} Success (\%) over 405 instances per open-weight cell (135 relay, 90 synchrony, 180 support), where $^r$ enables reasoning and other cells disable it. $^\ddagger$Proprietary single-repeat reference ($n{=}135$). Bold: open-weight best per column. `\texttt{--}': not evaluated in the formal grid.}
\label{tab:leaderboard-platformer}
\begin{tabular*}{\columnwidth}{@{}l@{\extracolsep{\fill}}cccccccc@{}}
\toprule
 & \multicolumn{5}{c}{Overall success (\%)} & \multicolumn{3}{c}{C-FL$^r$ by group (\%)} \\
\cmidrule(lr){2-6}\cmidrule(l){7-9}
Model & J-RT & C-RT & J-FL & C-FL$^r$ & C-RT$^r$ & Relay & Sync. & Supp. \\
\midrule
DS-V4 & 0.0 & 0.2 & 0.0 & 45.4 & 0.0 & 83.7 & 72.2 & 3.3 \\
GLM & 0.5 & 2.2 & 0.7 & 28.6 & \textbf{3.0} & 45.2 & 60.0 & 0.6 \\
Q-Flash & 1.0 & \textbf{3.5} & 4.2 & 40.5 & 0.0 & 77.8 & 64.4 & 0.6 \\
Q-27B & \textbf{1.2} & 0.5 & 4.4 & 45.7 & -- & 88.1 & 70.0 & 1.7 \\
Q-35B & 0.0 & 1.0 & 0.0 & 6.4 & -- & 8.9 & 15.6 & 0.0 \\
Gemma & 0.0 & 0.0 & \textbf{8.9} & 45.4 & -- & 80.7 & 83.3 & 0.0 \\
DS-V4.1 & 0.2 & 0.5 & 3.2 & \textbf{55.6} & -- & \textbf{97.0} & \textbf{85.6} & \textbf{9.4} \\
\midrule
GPT-6.1 Sol$^\ddagger$ & -- & -- & -- & 57.0 & -- & 93.3 & 93.3 & 11.7 \\
\bottomrule
\end{tabular*}
\end{table}

\begin{table}[t]
\centering\tablefont\setlength{\tabcolsep}{4pt}
\renewcommand{\arraystretch}{1.08}
\caption{\textbf{Raid leaderboard (10 agents).} Kills over 25 encounters (5 bosses $\times$ 5 repeats) with reasoning disabled. \emph{6-model matched} sums the six four-cell models ($n{=}150$), and \emph{All evaluated} adds DS-V4.1 C-FL (625 encounters total). All J-RT cells and DS-V4 or GLM C-RT enforce a 3\,s staleness gate, whereas Q-Flash, Q-35B, and Gemma C-RT (plus 20/25 Q-27B$^\dagger$ runs, with 5 at 3\,s, both 0\% kills) use a looser 5\,s window favoring chat.}
\label{tab:leaderboard-raid}
\begin{tabular*}{\columnwidth}{@{}l@{\extracolsep{\fill}}cccc@{}}
\toprule
 & \multicolumn{2}{c}{Real time} & \multicolumn{2}{c}{Fixed latency} \\
\cmidrule(lr){2-3}\cmidrule(l){4-5}
Model & J-RT & C-RT & J-FL & C-FL \\\midrule
DS-V4 & 3/25 & \textbf{9/25} & 9/25 & \textbf{20/25} \\
GLM & 11/25 & 8/25 & 10/25 & 19/25 \\
Q-Flash & 0/25 & 7/25 & 2/25 & 18/25 \\
Q-27B$^\dagger$ & 6/25 & 0/25 & 18/25 & 16/25 \\
Q-35B & \textbf{15/25} & 1/25 & 11/25 & 8/25 \\
Gemma & 0/25 & 1/25 & \textbf{19/25} & 17/25 \\
DS-V4.1 & -- & -- & -- & 19/25 \\
\midrule
6-model matched & \textbf{35/150} & 26/150 & 69/150 & \textbf{98/150} \\
All evaluated & \textbf{35/150} & 26/150 & 69/150 & \textbf{117/175} \\
\bottomrule\end{tabular*}
\end{table}

\subsection{Reasoning settings}
Crossing interface ({J}{=}\text{Jev}, {C}{=}\text{chat}) with clock ({FL}, {RT}) yields four non-reasoning cells (J-RT, C-RT, J-FL, C-FL), with superscript $^r$ marking explicit reasoning (C-FL$^r$, C-RT$^r$).
Jev runs without explicit reasoning.
Chat disables reasoning or enables it at requested low effort on GLM, Q-Flash, Q-27B, and DS-V4.1 and default effort on DS-V4, Q-35B, and Gemma (which expose no separate low template tier), verified across request payloads, templates, and response traces (supplementary).
Platformer evaluates J-RT, C-RT, J-FL, and C-FL$^r$ on all seven models, C-RT$^r$ on DS-V4, GLM, and Q-Flash, and C-FL ablations, while Raid evaluates the four non-reasoning cells.

\subsection{Metrics and statistics}
\label{sec:metrics}
All benchmark models run zero-shot with prompts and protocols fixed on prototype scenes before formal runs and zero tuning on scored levels or encounters.
Platformer scores clear rate and \emph{first-pull accuracy} against the 30\% uniform baseline on \emph{signal}, where resets otherwise allow trial-and-error clears, while Raid scores kill rate, action age, and stale-discard share.
Each logical instance counts once, pairing exact levels, seeds, and repeats via two-sided exact McNemar tests (plus level-wise sign tests on all-zero collapses).
Wipes, timeouts, stale aborts, and exhausted corrections count as failures, and the 10/12{,}555 DS-V4.1 chat episodes exhausting technical retries are scored zero (supplementary).

\section{Experiments}
\label{sec:results}

\subsection{Baselines and setup}
\label{sec:setup}
Across the seven open-weight models defined in \cref{sec:protocol}, each Platformer cell runs 135 levels three times for 405 episodes and each 10-agent Raid cell runs five bosses five times for 25 encounters.
The main matrix totals \nPlatformerEpisodes{} Platformer episodes and 3.44M requests over 341\,h across 31 cells, paired with 665 scored Raid encounters (\nRaidEncounters{} 10-agent and 40 full-roster runs), matched Platformer ablations, controlled Raid request replays, and a paused proprietary GPT-6.1 Sol~\cite{gpt61sol} solvability reference.

\subsection{Results and analysis}
\label{sec:main-results}
\label{sec:analysis}

\begin{figure}[t]
\centering
\includegraphics[width=\columnwidth]{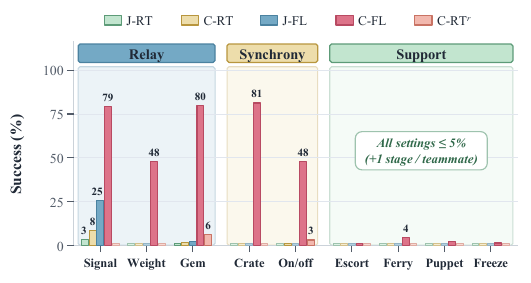}
\caption{\textbf{Platformer success per mechanism} pooled across seven models ($n{=}315$, or $135$ for $\text{C-RT}^r$). Reasoning paused chat (C-FL$^r$, labeled C-FL in plot) solves relay and synchrony while support stays $\le$5\%, whereas live and non-reasoning modes stay near zero outside \emph{signal} J-FL (25\%, \cref{sec:fast-expressive}). Bars $<$3\% omit labels.}
\label{fig:mechanisms}
\end{figure}

At the paused anchor (\cref{tab:leaderboard-platformer,tab:leaderboard-raid,fig:plane}), five open-weight C-FL$^r$ models clear 40.5--55.6\% of Platformer episodes, reaching 97.0\% on relay and 85.6\% on synchrony. DS-V4.1 at 55.6\% nearly matches proprietary GPT-6.1 Sol at \ceilingRate{} and tops it on relay at 97.0\% versus 93.3\%, while multi-stage support stays at 9.4\% and 11.7\% (\cref{fig:mechanisms}) as sequential hand-offs over 11--49\,s horizons concentrate clears at $N{=}2$.
Across all seven 10-agent Raid C-FL models, teams win 117/175 encounters at 66.9\%, clearing Gluth 33/35, Maexxna 32/35, Loatheb 27/35, and Anub'Rekhan 25/35, whereas 3D ice-block sheltering keeps Sapphiron at 0/125 across open-weight teams against 28/28 paused GPT-6.1 Sol reference kills on the same bosses (supplementary).

\begin{table}[t]
\centering
\tablefont
\setlength{\tabcolsep}{2.8pt}
\caption{\textbf{Matched single-factor Platformer ablations} (\%). Rows pair identical levels, seeds, and repeats while varying one factor, and split-clue \emph{signal} ($N{=}3,4$) scores unconditional first-pull accuracy.}
\label{tab:ablation}
\begin{tabular}{@{}llrrrr@{}}
\toprule
Single-factor intervention & Model & Control & Ablated & $\Delta$ & Pairs \\
\midrule
\multicolumn{6}{@{}l}{\emph{Clock: fixed latency to real time (reasoning chat, all mechanisms)}} \\
 & DS-V4 & 45.4 & 0.0 & \cellcolor{palCoral!40}$-$45.4 & 405 \\
 & Q-Flash & 40.5 & 0.0 & \cellcolor{palCoral!40}$-$40.5 & 405 \\
 & GLM & 28.6 & 3.0 & \cellcolor{palCoral!40}$-$25.7 & 405 \\
\midrule
\multicolumn{6}{@{}l}{\emph{Reasoning: on to off (fixed latency, free-text chat)}} \\
 & DS-V4 & 57.8 & 2.2 & \cellcolor{palCoral!40}$-$55.6 & 90 \\
 & GLM & 36.7 & 7.8 & \cellcolor{palCoral!40}$-$28.9 & 90 \\
\midrule
\multicolumn{6}{@{}l}{\emph{Channel: free text to fixed vocabulary (fixed latency, reasoning, signal)}} \\
Episode clear & DS-V4 & 95.6 & 57.8 & \cellcolor{palCoral!40}$-$37.8 & 45 \\
Episode clear & GLM & 75.6 & 4.4 & \cellcolor{palCoral!40}$-$71.1 & 45 \\
First pull ($N{=}3,4$) & DS-V4 & 93.3 & 23.3 & \cellcolor{palCoral!40}$-$70.0 & 30 \\
First pull ($N{=}3,4$) & GLM & 36.7 & 0.0 & \cellcolor{palCoral!40}$-$36.7 & 30 \\
\bottomrule
\end{tabular}
\end{table}

\begin{figure}[t]
\centering
\includegraphics[width=0.95\columnwidth]{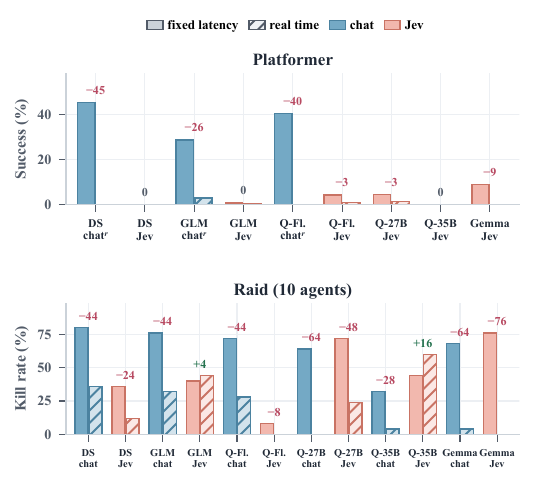}
\caption{\textbf{Per-model real-time cost across the six four-cell models} (\cref{tab:leaderboard-platformer,tab:leaderboard-raid}). Platformer C-FL$^r{\to}$C-RT$^r$ loses nearly all clears while J-FL starts near zero. In 10-agent Raid, chat drops 28--64\,pp on every model, whereas Jev halves DS-V4's loss (DS in plot), gains on Q-35B and GLM, holds 6/25 on Q-27B vs.\ 0/25 chat, and drops sharply on Q-27B and 1-GPU Gemma.}
\label{fig:clock}
\end{figure}

\paragraph{Finding 1: Think or react.}
\label{sec:think-react}
Configurations trading multi-second latency for explicit reasoning build a strong paused anchor yet collapse under live physics (\cref{fig:plane}a).
\textbf{Tightly coupled coordination requires deliberation.}
Without reasoning, no cell across all 14 non-reasoning live grids tops 3.5\% (Q-Flash C-RT) and paused Jev peaks at \jevBestRate{} on Gemma: across the eight non-signal mechanisms, live non-reasoning modes clear 8/5{,}040 episodes (0.16\%) and J-FL clears 7/2{,}520 (\cref{fig:mechanisms}).
Disabling reasoning on 90 matched paused episodes cuts DS-V4 from 57.8\% to 2.2\% ($p{<}10^{-14}$) and GLM from 36.7\% to 7.8\% ($p{<}10^{-5}$, \cref{tab:ablation}), even as GLM's median reply halves from 1.9 to 0.9\,s.
\textbf{Deliberation does not fit in real time.}
Going live across all 405 episodes drops reasoning chat from 38.2\% (464/1{,}215) to 1.0\% (12/1{,}215), hitting 0\% on DS-V4 and Q-Flash ($p{<}10^{-49}$) and 3.0\% on GLM ($p{<}10^{-28}$, \cref{tab:ablation,fig:plane,fig:clock}), while Jev shifts by 0 to $-$9\,pp: live reasoning takes 4.5\,s p50 and 19.8\,s 95th-percentile (p95) latency on GLM and 26.2--51.0\,s p50 on Q-Flash and DS-V4 versus 0.76--1.05\,s for Jev, drifting past physical windows.
\textbf{Simultaneous execution breaks under live jitter.}
On \emph{crate}, C-FL$^r$ clears 81\%(256/315) across 33, 39, and 45/45 runs on DS-V4, GLM, and Q-Flash (\cref{fig:mechanisms}), yet all 17 live grids (including C-RT$^r$) score 0/765 as multi-second delay breaks unison force.
\textbf{Prompt reflection cannot replace live deliberation.}
In gated self-reflection on live two-agent \emph{on/off} over 12 train and 32 validation episodes on separate bridge-width variants, GLM learns brief callouts, early flip-order agreement, and state-driven action, yet 30 held-out test runs reach 10/30 versus 7/30 ($p{=}0.58$) and ungated reflection misreads late rejected actions as waiting, falling to 1/15 (supplementary).

\paragraph{Finding 2: Fast or expressive.}
\label{sec:fast-expressive}
Optimizing for real-time responsiveness via the speed levers trades away channel expressiveness (\cref{fig:plane}), so sub-second scoring pays off selectively where tasks require no open-ended expression.
\textbf{A fixed vocabulary breaks private-clue relay.}
Restricting paused reasoning chat to the Jev vocabulary on identical observations cuts \emph{signal} clears from 95.6\% to 57.8\% on DS-V4 ($p{=}1.5{\times}10^{-5}$) and 75.6\% to 4.4\% on GLM ($p{<}10^{-9}$, \cref{tab:ablation}).
At $N{=}2$ with local clues, DS-V4 first-pull accuracy holds at 15/15 versus 13/15, whereas at $N{=}3,4$ with split clues it pulls in all 30 runs yet drops from 28/30 to 7/30 near the 30\% baseline via retries.
GLM drops from 11/30 right across 29 pulls to 0/30 across 2 pulls, noting missing attributes in thoughts without a token to request them and spending 92--97\% of interacts resetting versus 19--33\% in free text.
\textbf{Non-reasoning fast modes stay near chance on split clues.}
Step-level lever audits across five C-FL$^r$ grids (150 split-clue runs, alongside terminal-logged DS-V4.1 at 29/30 clears and Q-35B at 0/30) and six fast grids (180 runs) confirm this boundary: five-model C-FL$^r$ lands 98/150 right first pulls (65.3\%, or 98/147 committed, $p{<}10^{-19}$ vs.\ 30\%).
Although J-FL clears 25\% of \emph{signal} at 80/315 (\cref{fig:mechanisms}), split-clue first pulls hit 22/180 unconditional and 22/63 committed (34.9\%, $p{=}0.24$) via $N{=}2$ solo decoding and retries, while J-RT scores 0/180 across 8 pulls and C-RT guesses 11/36 with 144/180 unpulled.
Seat-aligned reconstruction of all 289 submissions across 135 J-FL runs on Gemma, Q-Flash, and Q-27B confirms fixed tokens never convey complete decodable clues across rooms (supplementary).
Instead, \textsc{go} forms \jevTopTokenShare{} of Jev tokens, and muting Jev messages cuts Q-Flash J-FL clears from 14/45 to 0/45 ($p{=}1.2{\times}10^{-4}$) and Q-27B split-clue pulls to 0/30 while Gemma keeps guessing at 20/45: fixed tokens coordinate \emph{when} to commit rather than \emph{which} lever to pull.
\textbf{Under pre-assigned raid roles, the compact Jev control stack withstands real time.}
Whereas Platformer isolates vocabulary on identical inputs, Raid compares the compact Jev control stack against full-state chat while holding each stack strictly fixed from FL to RT.
Within each stack, full-state chat leads when paused at 98/150 versus 69/150 kills (65.3\% vs.\ 46.0\%) yet drops 48.0\,pp live to 26/150 (17.3\%) despite the looser 5\,s window on 95/150 runs, whereas the compact Jev stack drops 22.7\,pp to overtake chat at 35/150 kills (23.3\%, \cref{tab:leaderboard-raid,fig:clock}).
Across the 12 ten-agent cells grouped by live p50 action age (\cref{fig:plane}b), mean kill-rate loss climbs from 8.0\,pp across five cells around 1--2\,s to 51.2\,pp across five cells at 2--3.5\,s (including 1-GPU Gemma Jev at 2.95\,s) and 64.0\,pp past 3.5\,s on Q-27B and Gemma chat.
Controlled single-factor GLM replays (supplementary) show stack co-design rather than endpoint speed alone drives this resilience: on identical flushed-cache single questions, Jev matches non-reasoning chat at 0.59 versus 0.64\,s at 10 agents and 0.67 versus 0.73\,s at 25 agents while avoiding format retries, and scaling options from 2 to 26 stays flat at 1.70--1.72\,s whereas chaining 1 to 3 questions rises from 0.63 to 0.89 to 1.16\,s via incremental prefill.
In closed-loop 10-agent Anub'Rekhan, Jev's projected state trims first-question prompts by 24--27\% to 11.4--11.7k tokens versus 14.2--14.8k for chat (supplementary), key-value (KV) prefix reuse answers follow-ups in 0.27--0.38\,s, zero JSON decoding saves chat's 36--49 output tokens per step (with zero reasoning tokens across all 60{,}377 Raid chat logs), and sustained kiting avoids halting every 7 yards, cutting stale discards from 17--26\% to 1--2\% (\cref{tab:raid25}).
Live Jev thus tops chat on Q-35B (15/25 vs.\ 1/25), GLM (11/25 vs.\ 8/25), and Q-27B (6/25 vs.\ 0/25), while DS-V4 and Q-Flash chat retain 9/25 and 7/25 from higher anchors.

\begin{table}[t]
\centering
\tablefont
\setlength{\tabcolsep}{2.4pt}
\caption{\textbf{Raid scaling from 10 to 25 agents on Anub'Rekhan.} Kills over five runs, p50 prompt tokens (summing Jev chains pre-cache), p50 per-request HTTP latency (vs.\ 4.1--5.2\,s chain age on C-RT and GLM J-RT in \cref{fig:plane}b), and live stale-discard share at five agent seats per serving replica.}
\label{tab:raid25}
\begin{tabular*}{\columnwidth}{@{}l@{\extracolsep{\fill}}lcccc@{}}
\toprule
Model & Cell & Kills & Tokens & Latency (s) & Stale (\%) \\
 & & 10 / 25 & 10 / 25 & 10 / 25 & 10 / 25 \\
\midrule
\multirow{4}{*}{DS-V4} & C-FL & 5/5 / 4/5 & 14.5k / 36.3k & 8.4 / 5.3 & -- \\
 & J-FL & 1/5 / 0/5 & 13.3k / 25.0k & 1.0 / 1.7 & -- \\
 & C-RT & 1/5 / 0/5 & 14.8k / 23.1k & 1.4 / 3.0 & 17 / 74 \\
 & J-RT & 0/5 / 0/5 & 12.6k / 24.1k & 1.0 / 1.1 & 1 / 19 \\
\midrule
\multirow{4}{*}{GLM} & C-FL & 5/5 / 5/5 & 14.4k / 32.9k & 4.1 / 6.5 & -- \\
 & J-FL & 0/5 / 4/5 & 19.2k / 32.1k & 1.2 / 3.1 & -- \\
 & C-RT & 1/5 / 0/5 & 14.2k / 19.3k & 2.0 / 3.3 & 26 / 79 \\
 & J-RT & 1/5 / 0/5 & 16.4k / 29.5k & 0.8 / 2.0 & 2 / 93 \\
\bottomrule
\end{tabular*}
\end{table}

\paragraph{Finding 3: Team size hurts differently across coupling regimes.}
\label{sec:team-size}
Scaling the squad taxes coordination even at the paused anchor in tightly coupled puzzles and drives loosely coupled raids past the 3\,s live gate (\cref{fig:plane}b).
\textbf{Platformer: coordination overhead grows with team size.}
Across the seven C-FL$^r$ grids, clears decline from \nTwoRate{} to \nThreeRate{} to \nFourRate{} across $N{=}2,3,4$ even at constant workload over 105 runs per size, from 85.7\% to 80.0\% to 71.4\% on \emph{signal} and 66.7\% to 47.6\% to 28.6\% on \emph{on/off}, while live Jev clears 12/945 at $N{=}2$ and 0/1{,}890 at $N{=}3,4$.
\textbf{Raid: roster scaling acts through concurrent serving latency.}
Scaling Anub'Rekhan to 25 agents at five seats per replica expands prompts to 19.3--36.3k tokens (\cref{fig:construction}E, \cref{tab:raid25}).
Paused teams win \wowTwentyFiveOpenFixed{} runs, including 13/15 across the three boss-solving cells in \cref{fig:plane}b (9/10 C-FL and 4/5 GLM J-FL via roster redundancy, vs.\ 0/5 DS-V4 J-FL), whereas live teams win \wowTwentyFiveOpenRealtime{} as stale discards hit 74--79\% in chat and 93\% in GLM Jev while DS-V4 J-RT wipes at 19\% stale.
Controlled GLM replays trace this surge to prompt length times concurrency: 25 concurrent cold 29--36k requests on one endpoint lift p50 latency from 2.4\,s solo to 31.6\,s (5.5\,s prefix-cached). At 10 agents, prefix caching keeps 0\% of chains past 3\,s versus 58\% cold, matching the 2.4\% formal stale rate, whereas a live 25-agent frame across five replicas takes 6.1\,s per chain with all 25 past 3\,s via 1.4\,s p95 queueing and 1.0\,s p50 / 1.8\,s p95 uncached prefill past the 1.3k header, versus 1.6--2.2\,s on static frames (supplementary).

\section{Conclusion and discussion}
\label{sec:discussion}
\label{sec:conclusion}

Together, our three findings explain why no single-channel mode is both responsive and capable in tightly coupled Platformer (\cref{fig:plane}a), whereas compact Raid scoring sustains live play within the staleness deadline under pre-assigned roles (\cref{fig:plane}b): explicit reasoning anchors paused planning and clue synthesis yet collapses under live physics, speed levers meet raid deadlines by trading away open-ended expression, and squad scaling taxes paused puzzles while pushing 25-agent raid serving past the staleness gate.

\paragraph{Dual-channel architectures and serving co-design.}
Because prompt self-reflection cannot close this structural gap (\cref{sec:think-react}), uniting sub-second control with open-ended coordination calls for dual-channel embodied teams akin to dual-system robot policies~\cite{rtc,smolvla,groot} and hierarchical real-time language agents~\cite{hla,dptagent,agilethinker}: a clock-synchronized scoring controller running continuously over compact role-scoped observations paired with an event-triggered asynchronous planner exchanging private clues, role reassignments, and multi-stage hand-off targets without blocking physical actuation.
Scaling such squads from small puzzles to 25-agent raids also requires co-designing prompt layout with multi-agent serving and prefix-aware KV reuse: GLM's hybrid linear-attention cache reuses whole prefill chunks and triples 20k-token second-question latency from 0.28 to 0.88\,s as chunk size grows from 8k to 32k, whereas full-attention Gemma holds at 0.19--0.39\,s across identical prefix lengths.

 \paragraph{Outlook.}
Because both released engines render synchronized RGB gameplay (\cref{fig:teaser}) and replay logged action-aged state trajectories into synchronized pixel video offline, \bench{} directly bridges structured multi-agent timing attribution with end-to-end VLA latency benchmarks~\cite{vlalagbench,lolplay,smolvla,groot} and learned dual-channel controllers across both coupling regimes.
Releasing all environments, deterministic server snapshots, and 13{,}200 step-logged episodes provides a reproducible foundation for co-designing multi-agent reasoning, communication, and serving under wall-clock constraints.
These resources support studies of team size and coupling in real-time coordination.
Pausing the world hides the physical price of thinking and speaking, and embodied agent teams must ultimately coordinate on a live clock.

\clearpage
\section*{LLM Usage Statement}
\textbf{LLMs as research subjects.} Only open-weight LLMs are evaluated in the main matrix. Proprietary models (GPT-6.1 Sol, GPT-6-luna, Claude Opus 5.5, among others) appear only in the Platformer solvability reference and in historical Raid pilots, including the pre-pull negotiation pilot (\cref{sec:raid}, supplementary); these results are reported separately and never pooled into open-weight totals.
\textbf{LLMs as research aids.} We used Claude (Anthropic, through Claude Code), Gemini-4-carbon (Google), and GPT-6.1 Sol and GPT-6-astra (OpenAI, through Codex).
\emph{Code:} these assistants wrote and debugged part of the benchmark harness and analysis scripts to author specifications; the authors reviewed the changes and tested them in end-to-end runs.
\emph{Figures:} these assistants generated layout drafts and drawing scripts for figures, which the authors revised, and all plotted values are computed from released logs.
\emph{Related work:} the assistants searched for candidate papers and checked citation metadata; the authors read each cited work and decided what to cite.
\emph{Text:} the assistants polished prose and produced reviewer-style critiques of drafts that the authors used for revision.
The authors verified all designs, numbers, and claims against released logs and take full responsibility for this paper.

{
    \small
    \bibliographystyle{ieeenat_fullname}
    \bibliography{main}

@String(CVPR  = {CVPR})

@String(ECCV  = {ECCV})

@String(NIPS  = {NeurIPS})

@String(ICLR  = {ICLR})

@inproceedings{balrog,
  title = {{BALROG: Benchmarking Agentic LLM and VLM Reasoning On Games}},
  author = {Davide Paglieri and Bart{\l}omiej Cupia{\l} and Samuel Coward and Ulyana Piterbarg and Maciej Wolczyk and Akbir Khan and Eduardo Pignatelli and {\L}ukasz Kuci{\'n}ski and Lerrel Pinto and Rob Fergus and Jakob Nicolaus Foerster and Jack Parker-Holder and Tim Rockt{\"a}schel},
  booktitle = ICLR,
  year = {2025}
}

@inproceedings{coela,
  title = {{Building Cooperative Embodied Agents Modularly with Large Language Models}},
  author = {Hongxin Zhang and Weihua Du and Jiaming Shan and Qinhong Zhou and Yilun Du and Joshua B. Tenenbaum and Tianmin Shu and Chuang Gan},
  booktitle = ICLR,
  year = {2024}
}

@inproceedings{partnr,
  title = {{PARTNR: A Benchmark for Planning and Reasoning in Embodied Multi-agent Tasks}},
  author = {Matthew Chang and Gunjan Chhablani and Alexander Clegg and Mikael Dallaire Cote and Ruta Desai and Michal Hlavac and Vladimir Karashchuk and Jacob Krantz and Roozbeh Mottaghi and Priyam Parashar and Siddharth Patki and Ishita Prasad and Xavier Puig and Akshara Rai and Ram Ramrakhya and Daniel Tran and Joanne Truong and John M. Turner and Eric Undersander and Tsung-Yen Yang},
  booktitle = ICLR,
  year = {2025}
}

@inproceedings{collabovercooked,
  title = {{Collab-Overcooked: Benchmarking and Evaluating Large Language Models as Collaborative Agents}},
  author = {Haochen Sun and Shuwen Zhang and Lujie Niu and Lei Ren and Hao Xu and Hao Fu and Fangkun Zhao and Caixia Yuan and Xiaojie Wang},
  booktitle = {EMNLP},
  pages = {4922--4951},
  year = {2025}
}

@inproceedings{multiagentbench,
  title = {{MultiAgentBench: Evaluating the Collaboration and Competition of LLM Agents}},
  author = {Kunlun Zhu and Hongyi Du and Zhaochen Hong and Xiaocheng Yang and Shuyi Guo and Zhe Wang and Zhenhailong Wang and Cheng Qian and Xiangru Tang and Heng Ji and Jiaxuan You},
  booktitle = {ACL},
  pages = {8580--8622},
  year = {2025}
}

@inproceedings{roar,
  title = {{ROAR: Benchmarking LMM Agents under Real-Time Constraints in Multiplayer Action-Shooter Games}},
  author = {Dawei Wang and Di Zhao and Jianran Yu and Chengming Zhou and Marci Chi Ma and Xiaoyang Liu and Beining Zhang and Shuliang Chu and Yun Sing Koh and Gary Ushaw and Richard Davison},
  booktitle = NIPS,
  year = {2026}
}

@article{realtimebench,
  title = {{Realtime-Bench: Can Frontier Models Solve Real-time Interactive Problems?}},
  author = {Jingyu Tang and Xu Yang and Zhehao Zhang and Zheng Wang and Qi Cheng and Haozhe Zhao and Manling Li and Wenxuan Li and Xide Xia and Jiaxin Pei},
  journal = {arXiv preprint arXiv:2610.22155},
  year = {2026}
}

@article{worldwontwait,
  title = {{The World Won't Wait: Evaluating and Teaching Agents Under a Live Clock}},
  author = {Ningxin Pan and Hanyu Li and Yeqing Shen and Ning Ding and Yehui Tang and Wentao Zhang},
  journal = {arXiv preprint arXiv:2610.20665},
  year = {2026}
}

@article{gymanythingrt,
  title = {{Gym-Anything-RT: Scaling Real-Time Environments for Vision-Language Agents}},
  author = {Pranjal Aggarwal and Sean Welleck},
  journal = {arXiv preprint arXiv:2610.37567},
  year = {2026}
}

@article{tickingcollab,
  title = {{Multi-agent Framework for Time-Sensitive Complementary Collaboration in Minecraft}},
  author = {Juheon Yi and Jinglu Wang and Xiaoyi Zhang and Yan Lu},
  journal = {arXiv preprint arXiv:2606.15684},
  year = {2026}
}

@article{gptnt,
  title = {{GPTNT: Benchmarking Real-Time Collaboration Between Multimodal Agents on Keep Talking And Nobody Explodes}},
  author = {Amit Parekh and Sabrina McCallum and Kareem Al-Hasan and Malvina Nikandrou and Alessandro Suglia and Ioannis Konstas},
  journal = {Transactions on Machine Learning Research},
  year = {2026},
  url = {https://arxiv.org/abs/2606.28514},
  note = {arXiv:2606.28514, \url{https://arxiv.org/abs/2606.28514}}
}

@article{omnigamearena,
  title = {{OmniGameArena: A Unified UE5 Benchmark for VLM Game Agents with Improvement Dynamics}},
  author = {Mingxian Lin and Shengju Qian and Yuqi Liu and Yi-Hua Huang and Yiyu Wang and Wei Huang and Yitang Li and Fan Zhang and Zeyu Hu and Lingting Zhu and Xin Wang and Xiaojuan Qi},
  journal = {arXiv preprint arXiv:2606.09826},
  year = {2026}
}

@inproceedings{vsbench,
  title = {{VS-Bench: Evaluating VLMs for Strategic Abilities in Multi-Agent Environments}},
  author = {Zelai Xu and Zhexuan Xu and Xiangmin Yi and Huining Yuan and Mo Guang and Kaiwen Long and Xinlei Chen and Yi Wu and Chao Yu and Yu Wang},
  booktitle = CVPR,
  pages = {21561--21572},
  year = {2026}
}

@article{alem,
  title = {{Benchmarking Open-Ended Multi-Agent Coordination in Language Agents}},
  author = {Kale-ab Abebe Tessera and Andras Szecsenyi and Cameron Barker and Alexander Rutherford and Davide Paglieri and Aidan Scannell and Henry Gouk and Elliot J. Crowley and Tim Rockt{\"a}schel and Amos Storkey},
  journal = {arXiv preprint arXiv:2606.08340},
  year = {2026}
}

@article{hanabi,
  title = {{The Hanabi Challenge: A New Frontier for AI Research}},
  author = {Nolan Bard and Jakob N. Foerster and Sarath Chandar and Neil Burch and Marc Lanctot and H. Francis Song and Emilio Parisotto and Vincent Dumoulin and Subhodeep Moitra and Edward Hughes and Iain Dunning and Shibl Mourad and Hugo Larochelle and Marc G. Bellemare and Michael Bowling},
  journal = {Artificial Intelligence},
  volume = {280},
  pages = {103216},
  year = {2020},
  doi = {10.1016/j.artint.2019.103216}
}

@inproceedings{cots,
  title = {{Collaborative Tree Search for Enhancing Embodied Multi-Agent Collaboration}},
  author = {Lizheng Zu and Lin Lin and Song Fu and Na Zhao and Pan Zhou},
  booktitle = CVPR,
  pages = {29513--29522},
  year = {2025}
}

@inproceedings{rtc,
  title = {{Real-Time Execution of Action Chunking Flow Policies}},
  author = {Kevin Black and Manuel Y. Galliker and Sergey Levine},
  booktitle = NIPS,
  volume = {38},
  pages = {37596--37620},
  year = {2025}
}

@article{smolvla,
  title = {{SmolVLA: A Vision-Language-Action Model for Affordable and Efficient Robotics}},
  author = {Mustafa Shukor and Dana Aubakirova and Francesco Capuano and Pepijn Kooijmans and Steven Palma and Adil Zouitine and Michel Aractingi and Caroline Pascal and Martino Russi and Andr{\'e}s Marafioti and Simon Alibert and Matthieu Cord and Thomas Wolf and R{\'e}mi Cad{\`e}ne},
  journal = {arXiv preprint arXiv:2506.01844},
  year = {2025}
}

@article{groot,
  title = {{GR00T N1: An Open Foundation Model for Generalist Humanoid Robots}},
  author = {{NVIDIA} and Johan Bjorck and Fernando Casta{\~n}eda and Nikita Cherniadev and Xingye Da and Runyu Ding and Linxi {``Jim''} Fan and Yu Fang and Dieter Fox and Fengyuan Hu and Spencer Huang and Joel Jang and Zhenyu Jiang and Jan Kautz and Kaushil Kundalia and Lawrence Lao and Zhiqi Li and Zongyu Lin and Kevin Lin and Guilin Liu and Edith Llontop and Loic Magne and Ajay Mandlekar and Avnish Narayan and Soroush Nasiriany and Scott Reed and You Liang Tan and Guanzhi Wang and Zu Wang and Jing Wang and Qi Wang and Jiannan Xiang and Yuqi Xie and Yinzhen Xu and Zhenjia Xu and Seonghyeon Ye and Zhiding Yu and Ao Zhang and Hao Zhang and Yizhou Zhao and Ruijie Zheng and Yuke Zhu},
  journal = {arXiv preprint arXiv:2503.14734},
  year = {2025}
}

@inproceedings{hla,
  title = {{LLM-Powered Hierarchical Language Agent for Real-time Human-AI Coordination}},
  author = {Jijia Liu and Chao Yu and Jiaxuan Gao and Yuqing Xie and Qingmin Liao and Yi Wu and Yu Wang},
  booktitle = {AAMAS},
  pages = {1219--1228},
  year = {2024}
}

@inproceedings{dptagent,
  title = {{Leveraging Dual Process Theory in Language Agent Framework for Real-time Simultaneous Human-AI Collaboration}},
  author = {Shao Zhang and Xihuai Wang and Wenhao Zhang and Chaoran Li and Junru Song and Tingyu Li and Lin Qiu and Xuezhi Cao and Xunliang Cai and Wen Yao and Weinan Zhang and Xinbing Wang and Ying Wen},
  booktitle = {ACL},
  pages = {4081--4108},
  year = {2025}
}

@inproceedings{agilethinker,
  title = {{Real-Time Reasoning Agents in Evolving Environments}},
  author = {Yule Wen and Yixin Ye and Yanzhe Zhang and Diyi Yang and Hao Zhu},
  booktitle = ICLR,
  year = {2026}
}

@inproceedings{roco,
  title = {{RoCo: Dialectic Multi-Robot Collaboration with Large Language Models}},
  author = {Zhao Mandi and Shreeya Jain and Shuran Song},
  booktitle = {ICRA},
  pages = {286--299},
  year = {2024}
}

@article{conventiongap,
  title = {{The Convention Gap: Beyond Literal Content in Human-AI Cooperation}},
  author = {Makoto Fukushima and Hua-Dong Xiong and {Moradi Pari}, Ehsan},
  journal = {arXiv preprint arXiv:2609.11489},
  year = {2026}
}

@inproceedings{mast,
  title = {{Why Do Multi-Agent LLM Systems Fail?}},
  author = {Mert Cemri and Melissa Z. Pan and Shuyi Yang and Lakshya A. Agrawal and Bhavya Chopra and Rishabh Tiwari and Kurt Keutzer and Aditya Parameswaran and Dan Klein and Kannan Ramchandran and Matei Zaharia and Joseph E. Gonzalez and Ion Stoica},
  booktitle = NIPS,
  volume = {38},
  pages = {135676--135729},
  year = {2025}
}

@article{lolplay,
  title = {{LOLPlay: Benchmarking Real-Time Visual Agents in League of Legends}},
  author = {Zhaojian Yu},
  journal = {arXiv preprint arXiv:2611.03685},
  year = {2026}
}

@article{mindcraft,
  title = {{Collaborating Action by Action: A Multi-agent LLM Framework for Embodied Reasoning}},
  author = {Isadora White and Kolby Nottingham and Ayush Maniar and Max Robinson and Hansen Lillemark and Mehul Maheshwari and Lianhui Qin and Prithviraj Ammanabrolu},
  journal = {arXiv preprint arXiv:2504.17950},
  year = {2025}
}

@inproceedings{gameworld,
  title = {{GameWorld: Towards Standardized and Verifiable Evaluation of Multimodal Game Agents}},
  author = {Mingyu Ouyang and Siyuan Hu and Kevin Qinghong Lin and Hwee Tou Ng and Mike Zheng Shou},
  booktitle = ECCV,
  pages = {41--59},
  year = {2026}
}

@inproceedings{orak,
  title = {{Orak: A Foundational Benchmark for Training and Evaluating LLM Agents on Diverse Video Games}},
  author = {Dongmin Park and Minkyu Kim and Beongjun Choi and Junhyuck Kim and Keon Lee and Jonghyun Lee and Inkyu Park and Byeong-Uk Lee and Jaeyoung Hwang and Jaewoo Ahn and Ameya S. Mahabaleshwarkar and Bilal Kartal and Pritam Biswas and Yoshi Suhara and Kangwook Lee and Jaewoong Cho},
  booktitle = ICLR,
  year = {2026}
}

@article{ringelmann,
  title = {{The Ringelmann Effect in Multi-Agent LLM Systems: A Scaling Law for Effective Team Size}},
  author = {Bla{\v{z}} Bertalani{\v{c}} and Carolina Fortuna},
  journal = {arXiv preprint arXiv:2606.02646},
  year = {2026}
}

@article{videogamebench,
  title = {{VideoGameBench: Can Vision-Language Models complete popular video games?}},
  author = {Alex L. Zhang and Thomas L. Griffiths and Karthik R. Narasimhan and Ofir Press},
  journal = {arXiv preprint arXiv:2505.18134},
  year = {2025}
}

@article{demarzo,
  title = {{AI agents can coordinate via majority-following beyond human scale}},
  author = {Giordano De Marzo and Claudio Castellano and David Garcia},
  journal = {Science Advances},
  volume = {12},
  number = {33},
  pages = {eaea6091},
  year = {2026},
  doi = {10.1126/sciadv.aea6091}
}

@inproceedings{agentworld,
  title = {{AgentWorld: Benchmarking Long-Horizon Collaboration of Multi-agent LLMs}},
  author = {Raphael Shu and Yusen Zhang and Jeffrey {(Young Min)} Cho and Jin Mo Yang and Yuan Yuan and Wenliang Zheng and Sharath Chandra Guntuku and Lyle Ungar and Zhou Yu and Rui Zhang},
  booktitle = {COLM},
  year = {2026}
}

@article{observeshare,
  title = {{Observe, Share, or Predict? Disentangling Partner Information in Embodied Multi-Agent Collaboration}},
  author = {Adri{\'a}n Szlatincs{\'a}n and Filippo Ziliotto and Bruno Lepri and Luciano Serafini and Massimiliano Luca and Tommaso Campari},
  journal = {arXiv preprint arXiv:2610.16895},
  year = {2026}
}

@article{vlalagbench,
  title = {{VLALagBench: Understanding When and Why VLA Inference Latency Matters}},
  author = {Qi Wen and Borui Xu and Hussein Amro and Hongshi Tan and Hanmin Lin and Chaoyi Ruan and Shanghao Liu and Gang Yang and Yuejiang Liu and Jiafei Duan and Bingsheng He and Jason Clemons and Christos Kozyrakis and Wenqi Jiang},
  journal = {arXiv preprint arXiv:2611.03103},
  year = {2026}
}

@article{organizedteams,
  title = {{Embodied LLM Agents Learn to Cooperate in Organized Teams}},
  author = {Xudong Guo and Kaixuan Huang and Jiale Liu and Wenhui Fan and Natalia V{\'e}lez and Qingyun Wu and Huazheng Wang and Thomas L. Griffiths and Mengdi Wang},
  journal = {IEEE Transactions on Computational Social Systems},
  volume = {13},
  number = {2},
  pages = {2514--2530},
  year = {2026},
  doi = {10.1109/TCSS.2025.3637527}
}

@article{glossogen,
  title = {{GlossoGen: Emergent Language in Complex Multi-Agent LLM Interactions}},
  author = {Elias Stengel-Eskin and Newton Sander and Carlos Bonetti and Sasha Boguraev and James Bowler and Hale Sirin and Simon Kirby},
  journal = {arXiv preprint arXiv:2609.01491},
  year = {2026}
}

@inproceedings{zscllm,
  title = {{Zero-Shot Coordination among LLM Agents}},
  author = {Adrian Hayler and Shashank Reddy Chirra and Andrei Lupu and Johannes Forkel and Bidipta Sarkar and Siheng Feng and Jakob Foerster},
  booktitle = NIPS,
  year = {2026}
}

@misc{agentwow,
  title = {{GPT-6 Astra Plays World of Warcraft for the First Time with agent-wow}},
  author = {{agent-wow}},
  howpublished = {\url{https://agent-wow.sh/gpt-6-astra-plays-world-of-warcraft-for-the-first-time-with-agent-wow/}},
  year = {2026},
  note = {Blog post, Oct.\ 2, 2026}
}

@inproceedings{sglang,
  title = {{SGLang: Efficient Execution of Structured Language Model Programs}},
  author = {Lianmin Zheng and Liangsheng Yin and Zhiqiang Xie and Chuyue Sun and Jeff Huang and Cody Hao Yu and Shiyi Cao and Christos Kozyrakis and Ion Stoica and Joseph E. Gonzalez and Clark Barrett and Ying Sheng},
  booktitle = NIPS,
  volume = {37},
  pages = {62557--62583},
  year = {2024}
}

@misc{azerothcore,
  title = {{AzerothCore: Complete Open Source and Modular Solution for MMO}},
  author = {{AzerothCore Contributors}},
  howpublished = {\url{https://github.com/azerothcore/azerothcore-wotlk}},
  year = {2026}
}

@misc{modplayerbots,
  title = {{mod-playerbots: AzerothCore Playerbots Module}},
  author = {{mod-playerbots Contributors}},
  howpublished = {\url{https://github.com/mod-playerbots/mod-playerbots}},
  year = {2026}
}

@misc{modale,
  title = {{mod-ale: Eluna Lua Engine Module for AzerothCore}},
  author = {{Eluna and AzerothCore Contributors}},
  howpublished = {\url{https://github.com/azerothcore/mod-eluna}},
  year = {2026}
}

@article{deepseekv4,
  title = {{DeepSeek-V4: Towards Highly Efficient Million-Token Context Intelligence}},
  author = {{DeepSeek-AI}},
  journal = {arXiv preprint arXiv:2606.19348},
  year = {2026}
}

@article{deepseekv41,
  title = {{DeepSeek-V4.1-Flash: Pushing the Limits of KV Cache Compression}},
  author = {{DeepSeek-AI}},
  journal = {arXiv preprint arXiv:2609.19969},
  year = {2026}
}

@article{glm5,
  title = {{GLM-5: from Vibe Coding to Agentic Engineering}},
  author = {{GLM-5-Team}},
  journal = {arXiv preprint arXiv:2602.15763},
  year = {2026}
}

@misc{glm53,
  title = {{GLM-5.3-Flash Model Card}},
  author = {{Zhipu AI}},
  howpublished = {\url{https://huggingface.co/zai-org/GLM-5.3-Flash}},
  year = {2026}
}

@article{qwen38next,
  title = {{On the Design of Qwen3.8-Next Architecture: Evaluation, Efficiency, and Training Stability}},
  author = {Zihan Qiu and Zekun Wang and Xiao Li and Yanpeng Li and Yang Xu and Yixuan Wang and Huaqing Zhang and Rui Men and Bochao Mao and Chengruidong Zhang and Fan Zhou and Hao Luo and Haofeng Huang and Haoran Lian and Haoyan Huang and Hongqing Chen and Jianwei Zhang and Jing Xu and Junjie Wang and Langshi Chen and Liangyu Wang and Linlang Jiang and Man Yuan and Minmin Sun and Peng Jin and Siqi Zhang and Siyu Wang and Xingzhang Ren and Yakai Wang and Yi Zhang and Yiming Dong and Yizhong Cao and Yubo Ma and Yunfei Mao and Bo Zheng and Dayiheng Liu},
  journal = {arXiv preprint arXiv:2608.30320},
  year = {2026}
}

@misc{qwen38flashnext,
  title = {{Qwen3.8-Flash-Next Model Card}},
  author = {{Qwen Team}},
  howpublished = {\url{https://huggingface.co/Qwen/Qwen3.8-Flash-Next}},
  year = {2026}
}

@misc{qwen3827b,
  title = {{Qwen3.8-27B Model Card}},
  author = {{Qwen Team}},
  howpublished = {\url{https://huggingface.co/Qwen/Qwen3.8-27B}},
  year = {2026}
}

@misc{qwen35,
  title = {{Qwen3.5-35B-A3B Model Card}},
  author = {{Qwen Team}},
  howpublished = {\url{https://huggingface.co/Qwen/Qwen3.5-35B-A3B}},
  year = {2026}
}

@misc{gemma4,
  title = {{Gemma 4 Model Card}},
  author = {{Gemma Team}},
  howpublished = {\url{https://huggingface.co/google/gemma-4-31B-it}},
  year = {2026}
}

@article{gemma4report,
  title = {{Gemma 4 Technical Report}},
  author = {{Gemma Team}},
  journal = {arXiv preprint arXiv:2607.02770},
  year = {2026}
}

@misc{gpt61sol,
  title = {{GPT-6.1 Sol Model Documentation}},
  author = {{OpenAI}},
  howpublished = {\url{https://platform.openai.com/docs/models}},
  year = {2026}
}
}

\clearpage\onecolumn
\raggedbottom

\setcounter{section}{0}
\setcounter{table}{0}
\setcounter{figure}{0}
\renewcommand{\thesection}{S\arabic{section}}
\renewcommand{\thetable}{S\arabic{table}}
\renewcommand{\thefigure}{S\arabic{figure}}
\renewcommand{\theHsection}{S\arabic{section}}
\renewcommand{\theHtable}{S\arabic{table}}
\renewcommand{\theHfigure}{S\arabic{figure}}
\begin{center}
{\Large\bfseries \thetitle}\\[0.5em]
{\large Supplementary Material}
\end{center}
\vspace{0.5em}

\paragraph{Accompanying videos.}
The accompanying \texttt{anc/videos/} directory provides synchronized RGB gameplay demonstrations across both \bench{} worlds: a nine-mechanism compilation and individual mechanism clips in Platformer (\texttt{anc/videos/platformer/}), alongside 10- and 25-agent Raid encounter completions on Maexxna, Gluth, and Anub'Rekhan (\texttt{anc/videos/wow/}). Open \texttt{anc/videos/index.html} for browser playback; \texttt{anc/videos/README.md} lists clip descriptions and chapter timestamps.

\noindent This document details the two benchmark worlds (\cref{sec:supp-env}), the decision interfaces and prompt structure (\cref{sec:supp-interfaces}), the evaluated models and reasoning verification (\cref{sec:supp-deploy}), control-stack and serving latency attribution (\cref{sec:supp-latency}), complete evaluation results (\cref{sec:supp-results}), the split-clue \emph{signal} audit (\cref{sec:supp-signal}), gated self-reflection (\cref{sec:supp-reflection}), the pre-pull negotiation pilot (\cref{sec:supp-planning}), proprietary solvability references (\cref{sec:supp-sol}), the scoring protocol (\cref{sec:supp-migration}), and release licensing (\cref{sec:supp-release}). Complete rendered prompts and shared tactical plans accompany this document in \texttt{anc/prompts/} and \texttt{anc/plans/}.

\section{Benchmark details}
\label{sec:supp-env}

\Cref{tab:stats} summarizes the setup and evaluation scale of \bench{}, spanning \nPlatformerEpisodes{} Platformer episodes across 31 model-condition grids and 665 scored Raid encounters (\nRaidEncounters{} 10-agent encounters across the six four-cell models plus DS-V4.1 C-FL, paired with 40 full-roster 25-agent encounters).
\begin{table}[H]
\centering
\small
\setlength{\tabcolsep}{6pt}
\begin{tabular}{@{}lr@{}}
\toprule
\multicolumn{2}{c}{\textbf{Platformer (tightly coupled, 120\,Hz physics)}} \\
\midrule
Mechanisms (relay / synchrony / support) & 9 (3 / 2 / 4) \\
Team sizes & $N{=}2,3,4$ \\
Paired levels (mechanism $\times$ $N$ $\times$ 5 seeds) & 135 \\
Episodes per cell (135 levels $\times$ 3 repeats) & 405 \\
Scored open-weight model-condition grids & 31 \\
Scored Platformer episodes & \nPlatformerEpisodes{} \\
Closed-loop decision requests & 3.44M \\
Simulated gameplay duration & 341\,h \\
\midrule
\multicolumn{2}{c}{\textbf{Raid (loosely coupled, 1\,s lockstep MMO)}} \\
\midrule
Naxxramas bosses & 5 \\
Squad sizes & 10, 25 \\
Classes / specializations (10 / 25 agents) & 8 / 10, 10 / 19 \\
Structured command types & 13 \\
Scored 10-agent encounters & \nRaidEncounters{} \\
Scored 25-agent encounters & 40 \\
Total scored Raid encounters & 665 \\
\bottomrule
\end{tabular}
\caption{\textbf{Summary of benchmark scale and evaluation coverage in \bench{}.} Open-weight counts span the 31 formal Platformer grids (12{,}555 episodes) and 665 Raid encounters (13{,}220 scored episodes total); proprietary solvability references are reported separately (\cref{sec:supp-sol}).}
\label{tab:stats}
\end{table}

\paragraph{Platformer.}
Physics advances at 120\,Hz while each agent receives a structured room-scoped snapshot at 25\,Hz containing its own state, visible teammates, local entities, hazards, and room-local clues.
Each agent selects among 15 key-timeline actions (move left or right for 120, 240, or 400\,ms; jump left, in place, or right for 240 or 400\,ms; release; interact; or hold the current action).
\Cref{tab:supp-mechanisms} details the cooperative task and scripted reference clear time across $N{=}2,3,4$ for all nine mechanisms; deterministic input replay clears all 135 levels in fresh worlds while failing every level when the cooperative trigger is removed.
\begin{table}[H]\centering\small\setlength{\tabcolsep}{4pt}
\begin{tabular}{@{}lp{6.8cm}ccc@{}}\toprule
Mechanism & Cooperative task & $N{=}2$ & $N{=}3$ & $N{=}4$ \\\midrule
\multicolumn{5}{@{}l}{\emph{Relay: private clues or items cross isolated rooms}} \\
Signal & Decode a door lever from attributes, table, and manual split across rooms & 4.59--5.84 & 4.59--5.84 & 4.59--5.84 \\
Weight & Carry loads matching privately observed counterweight windows (6$\to$5$\to$6..7) & 14.64--15.27 & 15.82--16.45 & 23.71--24.75 \\
Gem & Hand a gem across one-way room membranes ($N{-}1$ relays) to its consumer & 1.27--1.42 & 2.17--2.43 & 3.07--3.45 \\
\midrule
\multicolumn{5}{@{}l}{\emph{Synchrony: shared physical state acted on simultaneously or in turn}} \\
Crate & Push one heavy shielded crate with all $N$ teammates applying force together & 5.67--5.77 & 5.79--6.30 & 6.42--7.06 \\
On/off & Cross paired red/blue bridges as teammates flip shared state R$\to$B$\to$R in turn & 5.43--5.76 & 5.43--5.76 & 5.43--5.76 \\
\midrule
\multicolumn{5}{@{}l}{\emph{Support: one physical assistance stage per added teammate}} \\
Escort & $N$-stage human ladder to high ledges; each agent supports and climbs in turn & 20.40--24.33 & 30.95--36.85 & 41.15--49.02 \\
Ferry & $N$ crossings on a hazard ferry; teammates alternate driving and projectile shielding & 15.45--17.63 & 25.75--29.02 & 34.88--39.29 \\
Puppet & $N$ control-ring stages; teammates alternate driving a partner's moving platform & 17.07--20.09 & 25.07--26.09 & 33.07--34.09 \\
Freeze & $N$ control-ring stages; teammates alternate freezing a hazard pool for crossings & 10.68--12.68 & 15.72--18.72 & 20.75--24.75 \\
\bottomrule\end{tabular}
\caption{Platformer mechanisms grouped by inter-agent dependency and scripted reference clear times (s, range across five paired seeds). Deterministic replay clears 135/135 levels.}
\label{tab:supp-mechanisms}\end{table}

\paragraph{Signal mechanism and necessity of cross-room communication.}
\label{sec:supp-signal-table}
In \emph{signal}, the safe door lever is redrawn every 8 game seconds, and one teammate's sign lights during the first second of each cycle.
The door holder observes one symbol attribute and the 12-lamp panel.
At $N{=}2$, both the symbol-to-lamp code table and the step-offset manual reside in the holder's own room as a local-lookup control; at $N{=}3$, both reside in a teammate's room; and at $N{=}4$, they are partitioned across two separate teammates' rooms.
Two wrong lever pulls fail an attempt, resetting the segment and redrawing the code.
At $N{=}3,4$, permuting the hidden manual entries can make any lever uniquely correct while leaving the holder's entire initial observation identical, proving that no policy ignoring teammate messages can exceed the 30\% uniform baseline: solving split-clue levels strictly requires relaying cross-room clues within the 8\,s redraw window.

\paragraph{Raid.}
Raid executes Naxxramas encounters on a production AzerothCore (World of Warcraft 3.3.5a) server with \texttt{mod-playerbots} and \texttt{mod-ale} under 1\,s lockstep control. \Cref{tab:supp-roster,tab:supp-commands,tab:supp-obs} specify the 10- and 25-agent rosters, the 13 command types, and the structured observation schema.
\begin{table}[H]\centering\footnotesize\setlength{\tabcolsep}{3pt}
\begin{tabular}{@{}rllll@{}}\toprule
\multicolumn{5}{c}{\textbf{10 agents}}\\\midrule \# & Race & Specialization & Role & Talents \\\midrule
01 & Blood elf & Protection Paladin & tank & 0/53/18 \\
02 & Tauren & Blood Death Knight & tank & 43/23/5 \\
03 & Blood elf & Holy Paladin & healer & 51/20/0 \\
04 & Troll & Discipline Priest & healer & 53/18/0 \\
05 & Blood elf & Retribution Paladin & dps & 11/5/55 \\
06 & Orc & Enhancement Shaman & dps & 19/52/0 \\
07 & Orc & Marksmanship Hunter & dps & 7/54/10 \\
08 & Troll & Fire Mage & dps & 20/51/0 \\
09 & Orc & Demonology Warlock & dps & 0/54/17 \\
10 & Tauren & Balance Druid & dps & 58/0/13 \\
\bottomrule\end{tabular}\quad
\begin{tabular}{@{}rllll@{}}\toprule
\multicolumn{5}{c}{\textbf{25 agents}}\\\midrule \# & Race & Specialization & Role & Talents \\\midrule
01 & Blood elf & Protection Paladin & tank & 0/53/18 \\
02 & Tauren & Blood Death Knight & tank & 43/23/5 \\
03 & Orc & Frost Death Knight & dps & 1/52/18 \\
04 & Blood elf & Holy Paladin & healer & 51/20/0 \\
05 & Blood elf & Holy Paladin & healer & 51/20/0 \\
06 & Troll & Discipline Priest & healer & 53/18/0 \\
07 & Tauren & Restoration Druid & healer & 18/0/53 \\
08 & Orc & Unholy Death Knight & dps & 0/17/54 \\
09 & Orc & Unholy Death Knight & dps & 0/17/54 \\
10 & Tauren & Feral Druid (cat) & dps & 0/55/16 \\
11 & Tauren & Balance Druid & dps & 58/0/13 \\
12 & Orc & Survival Hunter & dps & 0/15/56 \\
13 & Orc & Survival Hunter & dps & 0/15/56 \\
14 & Orc & Survival Hunter & dps & 0/15/56 \\
15 & Troll & Arcane Mage & dps & 56/3/12 \\
16 & Blood elf & Retribution Paladin & dps & 11/5/55 \\
17 & Troll & Shadow Priest & dps & 14/0/57 \\
18 & Orc & Assassination Rogue & dps & 51/13/7 \\
19 & Orc & Assassination Rogue & dps & 51/13/7 \\
20 & Troll & Elemental Shaman & dps & 57/14/0 \\
21 & Orc & Enhancement Shaman & dps & 19/52/0 \\
22 & Orc & Affliction Warlock & dps & 55/0/16 \\
23 & Orc & Demonology Warlock & dps & 0/54/17 \\
24 & Orc & Affliction Warlock & dps & 55/0/16 \\
25 & Orc & Arms Warrior & dps & 55/8/8 \\
\bottomrule\end{tabular}
\caption{Raid rosters at 10 agents (8 classes, 10 specializations) and 25 agents (10 classes, 19 specializations). Each seat is controlled by an independent agent; pets and totems belong to their owner.}\label{tab:supp-roster}\end{table}

\begin{table}[H]\centering\small
\begin{tabular}{@{}lp{9cm}@{}}\toprule Command & Effect \\\midrule
\texttt{cast} & cast a unit-targeted spell (including interrupts, taunts, dispels, and Auto Shot initiation) \\
\texttt{ground\_cast} & cast a ground-targeted spell at a 3D world coordinate (validated natively) \\
\texttt{item\_cast} & activate an equipped item or weapon effect \\
\texttt{attack} & start melee or ranged attack on a target without automatic chasing \\
\texttt{move} & move toward an XY coordinate (up to 7 yards per 1\,s lockstep tick in chat; sustained direction in Jev) \\
\texttt{face} & turn character facing toward a bearing or target unit \\
\texttt{stop\_cast} & cancel the active spell cast or channel \\
\texttt{stop\_attack} & halt automatic attacks \\
\texttt{stop\_move} & halt character movement \\
\texttt{pet\_attack} & command pet to attack a target \\
\texttt{pet\_move} & command pet to move to a position \\
\texttt{pet\_stop} & command pet to stop current action \\
\texttt{pet\_cast} & command pet to cast a pet ability \\
\bottomrule\end{tabular}
\caption{The 13 structured Raid command types.}\label{tab:supp-commands}\end{table}

\begin{table}[H]\centering\small
\begin{tabular}{@{}lp{9.5cm}@{}}\toprule Block & Structured fields \\\midrule
Battlefield (shared) & \texttt{episode\_id}, \texttt{tick}, \texttt{sim\_ms}, \texttt{map\_id}, \texttt{instance\_id}, \texttt{encounter\_state}, \texttt{roster}, \texttt{units}, \texttt{objects}, \texttt{events}, \texttt{signals}, \texttt{areas} (geometry, signed distances, observed victims) \\
UnitState & \texttt{name}, \texttt{kind}, \texttt{disposition}, \texttt{alive}, \texttt{position}, \texttt{facing}, \texttt{health}, \texttt{resources}, \texttt{states}, \texttt{buffs}, \texttt{debuffs}, \texttt{cast}, \texttt{target}; threat table exposed to tank seats \\
Self state (per agent) & \texttt{spells} (ready combat spells with description, cost, cast time, cooldown, duration, range, \texttt{legal\_targets}), \texttt{gcd}, \texttt{runes}, \texttt{melee\_targets}, \texttt{action\_results}, \texttt{task\_status}, \texttt{companions}, \texttt{items} \\
Triggers \& active state & wake triggers, active one-shot action, and previous command rejection feedback \\
\bottomrule\end{tabular}
\caption{Raid observation schema delivered per decision tick (\texttt{null} denotes unknown; empty list denotes verified empty).}\label{tab:supp-obs}\end{table}

\paragraph{Shared plans and seat duties.}
Every encounter attaches one fixed shared tactical plan to every seat's observation (complete texts in \texttt{anc/plans/}). \Cref{tab:supp-seats10} condenses the 10-agent plans into per-seat duties matching \cref{tab:supp-roster} (`--' indicates standard role execution). The 25-agent Anub'Rekhan plan analogously assigns the boss tank, Crypt Guard tank, dedicated tank healers, opening puller, and spread geometry.
\begin{table}[H]\centering\scriptsize\setlength{\tabcolsep}{2.5pt}
\begin{tabular}{@{}rlp{2.8cm}p{2.7cm}p{2.6cm}p{2.7cm}p{2.6cm}@{}}\toprule
\# & Character & Anub'Rekhan & Maexxna & Loatheb & Gluth & Sapphiron \\\midrule
01 & Naxguard & tanks Crypt Guards; Righteous Fury, Devotion Aura, Sanctuary & taunts if tank dies; gathers Spiderlings with Consecration & taunts if tank dies & swaps boss tanking with \#02 at 3 Mortal Wound stacks & taunts if tank dies; stands at boss side \\
02 & Naxblood & boss tank, ranged-opening pull, faces boss away & opening tank, faces boss away & opening tank & swaps with \#01 at 3 stacks & opening tank \\
03 & Naxlight & heals \#02; Kings & heals tank; Cleanse on Necrotic Poison & heals in aura-free windows & heals tanks first, raid after Decimate & heals \\
04 & Naxshield & heals \#01 and raid; Fortitude & tops raid before Web Spray & heals in aura-free windows; Power Word: Shield & heals tanks first, raid after Decimate & Dispel Magic on magic Life Drain \\
05 & Naxjustice & assists add control; Retribution Aura, Might & -- & kills Spores next to boss & -- & -- \\
06 & Naxstorm & Windfury Totem & area damage on Spiderlings & kills Spores next to boss & -- & -- \\
07 & Naxarrow & adds as needed & kills Web Wraps & -- & Tranquilizing Shot removes Enrage & -- \\
08 & Naxflame & adds as needed & kills Web Wraps & -- & kills Zombie Chows; area damage after Decimate & Remove Curse on curse Life Drain \\
09 & Naxdemon & adds as needed & area damage on Spiderlings & -- & kills Zombie Chows; area damage after Decimate & -- \\
10 & Naxmoon & Mark of the Wild & Abolish Poison if \#03 cannot & -- & kills Zombie Chows; area damage after Decimate & Remove Curse on curse Life Drain \\
\bottomrule\end{tabular}
\caption{Per-seat duties of the 10-agent roster condensed from \texttt{anc/plans/}. Unlisted damage dealers focus the boss; execution is measured strictly from closed-loop trajectories.}\label{tab:supp-seats10}\end{table}

\paragraph{Standardized pre-pull state.}
Every Raid encounter begins from an identical deterministic snapshot so outcomes reflect closed-loop combat coordination alone: the shared plan is attached, the combat clock starts at pull, and every agent's initial task is \texttt{wait}.
\begin{enumerate}\setlength\itemsep{0pt}
\item \emph{Restage.} Combat state and threat are cleared; the boss resets to full health at spawn with no aura, cast, or threat; all members are resurrected with non-passive auras cleared (preserving talents, glyphs, gems, and set bonuses), cooldowns and runes reset, gear repaired, resources refilled, and temporary summons dismissed.
\item \emph{Seats.} Agents stand on a 4-yard staging grid (two columns at 10 agents, five at 25) at a surveyed safe staging point outside pull aggro radius.
\item \emph{Buffs and loadout.} Full raid and class self-buffs are applied at maximum rank with health and mana topped off; Hunter, Warlock, and Unholy Death Knight pets start at full health with standard weapon enchantments active and no external flasks or food.
\item \emph{Verification.} Combat starts only once the snapshot verifies a full-health unengaged boss (plus two unengaged Crypt Guards in 25-agent Anub'Rekhan) and all roster seats alive at full resources, off cooldown, and matching their buff, pet, and enchantment template.
\end{enumerate}

\section{Interfaces and prompts}
\label{sec:supp-interfaces}

\paragraph{Chat.}
Chat outputs a single JSON object specifying an action label and, in Platformer, an optional free-text broadcast. Malformed Platformer JSON receives one format retry before falling back to \texttt{REL}; Raid schema violations return the validation error for correction, failing the encounter if a seat exhausts corrections on three consecutive decisions.
\paragraph{Jev.}
Jev scores candidate actions and vocabulary tokens in a single forward pass per question on the native SGLang scoring endpoint, executing the highest-probability valid option without autoregressive decoding. In Raid, each decision traverses a compact choice chain: action type, followed by spell, target, or map direction (skipping deterministic single-option steps, and inserting a target-group step at 25 agents).
\paragraph{Vocabulary.}
Platformer Jev uses 14 single-token values in real time (\textsc{none}, \textsc{ready}, \textsc{wait}, \textsc{go}, \textsc{done}, \textsc{help}, four directions, four seat colors), expanding under fixed latency to three fields (six signals, \textsc{none} plus four directions, \textsc{none} plus four colors) spanning 150 combinations.

\paragraph{Prompts.}
\Cref{tab:supp-prompts} lists the ordered prompt layers of each interface. Exact rendered prompts on recorded opening frames are provided in \texttt{anc/prompts/}: a Platformer chat prompt for \emph{signal} ($N{=}2$) and matched Raid-10 chat and Jev prompts for the same seat on Anub'Rekhan, alongside a schema-valid reply. Fixed-latency prompts change only the clock specification, and Raid-25 prompts substitute the 25-agent roster and plan.
\begin{table}[H]\centering\small\setlength{\tabcolsep}{4pt}
\begin{tabular}{@{}lp{11cm}@{}}\toprule
Prompt & Layers, in order \\\midrule
Platformer chat, system & task and team-finish rules; room geometry and visibility; physics; segment mechanics; action labels; clock; communication channel; output format \\
Platformer chat, user & seat; current snapshot; recent snapshots; team chat inbox; selectable candidates \\
Raid chat, system & common rules; control protocol; role; class; encounter; shared plan \\
Raid chat, user & decision schema; role; routine spells; full observation; current task; previous rejection \\
Raid Jev, rules & common rules, control protocol, role, class, and concise boss facts, carried in the request input \\
Raid Jev, questions & projected observation; action type, then spell, target, or direction (plus target group at 25 agents) \\
\bottomrule\end{tabular}
\caption{Ordered prompt layers per interface for the accompanying files in \texttt{anc/prompts/}.}\label{tab:supp-prompts}\end{table}

\section{Models and inference settings}
\label{sec:supp-deploy}

\Cref{tab:supp_deployment} lists all seven open-weight checkpoints and their verified reasoning tiers. Within every model, Chat and Jev share identical weights, serving endpoints, and task protocols.
Reasoning modes are verified across three layers: the HTTP request payload, the rendered tokenizer chat template, and response token traces. Models exposing a dedicated low-effort reasoning tier (DS-V4.1, GLM, Q-Flash, Q-27B) run $\text{C-FL}^r$ and $\text{C-RT}^r$ at low effort, whereas checkpoints without a separate low template tier (DS-V4, Q-35B, Gemma; e.g., DS-V4 renders identical templates across low, high, and max) run at default effort. All non-reasoning cells disable thinking in the template, verified by zero reasoning tokens across all 60{,}377 usage-logged Raid chat responses.
\begin{table}[H]\centering\small\setlength{\tabcolsep}{6pt}
\begin{tabular}{@{}lll@{}}\toprule
Abbrev. & Checkpoint & Reasoning setting in C-FL$^r$ / C-RT$^r$ \\\midrule
DS-V4 & DeepSeek-V4-Flash & default effort (no distinct low template tier) \\
DS-V4.1 & DeepSeek-V4.1-Flash-1017 & requested low effort \\
GLM & GLM-5.3-Flash & requested low effort \\
Q-Flash & Qwen3.8-Flash-Next & requested low effort \\
Q-27B & Qwen3.8-27B & requested low effort \\
Q-35B & Qwen3.5-35B-A3B & default effort (no distinct low template tier) \\
Gemma & Gemma-4-31B-it & default effort (no distinct low template tier) \\
\bottomrule\end{tabular}
\caption{Evaluated open-weight checkpoints and template-verified reasoning settings on shared weights.}\label{tab:supp_deployment}\end{table}

\section{Control-stack and serving latency attribution}
\label{sec:supp-latency}

To disentangle interface speed, control-stack co-design, KV prefix caching, and multi-agent concurrency without simulator variance, we replay recorded Raid and Platformer HTTP requests directly against dedicated serving replicas.
In Raid, each Jev decision traverses a short question chain on the same observation (\cref{sec:supp-interfaces}); we time the first question (q1) with a flushed cache and the follow-up question (q2) conditioned on q1's observation and selected branch, reading exact prefix reuse from the server's uncached-prefill counter.

\paragraph{Architecture-dependent KV prefix reuse.}
Varying prompt length from 9.9k to 32.0k tokens on recorded 25-agent frames across chunked-prefill sizes 4096, 8192, 16384, and 32768 (five repeats per setting, 140 q1/q2 pairs; \cref{tab:supp-chunk}) isolates how hybrid linear-attention caching interacts with multi-question chains.
GLM-5.3-Flash combines 34 KDA linear-attention layers with 11 sparse-attention layers and reuses q1's shared prefix strictly in whole prefill chunks: at chunk size 8192, q2 reuses 8{,}192 tokens on 9.9k--16.7k prompts, 16{,}384 at 20k, and 24{,}576 at 32k.
Raising chunk size to 32768 marginally trims q1 at 32k tokens (1.47 to 1.36\,s) yet forfeits sub-chunk reuse, tripling 20k-token q2 latency from 0.28 to 0.88\,s and lifting 32k-token q2 from 0.44 to 1.36\,s, whereas chunk size 8192 answers 10-agent follow-up questions (9.9--15.3k tokens) in 0.27--0.38\,s while preserving identical q2 choices across all 105 comparisons.
Replaying calibrated prompts of matching lengths on full softmax-attention Gemma-4-31B-it across chunk sizes 4096, 8192, and 16384 (105 pairs) reuses all but the final 743 branch tokens regardless of chunk boundaries (e.g., 31{,}231 of 31{,}974 tokens at chunk 4096), holding q2 at 0.19--0.39\,s across every chunk size.
Whole-chunk sensitivity thus stems from hybrid linear-attention cache granularity rather than the Jev scoring interface.

\begin{table}[H]
\centering
\scriptsize
\setlength{\tabcolsep}{4pt}
\begin{tabular}{@{}rrrrrr@{}}
\toprule
q1 tokens & q1 (8192) & \multicolumn{4}{c}{q2 latency in ms (reused prefix tokens) at chunk size} \\
\cmidrule(l){3-6}
 & (s) & 4096 & 8192 & 16384 & 32768 \\
\midrule
9{,}921 & 0.63 & 266 (8.2k) & 265 (8.2k) & 484 (0) & 406 (0$^\ast$) \\
11{,}902 & 0.63 & 266 (8.2k) & 281 (8.2k) & 547 (0) & 453 (0$^\ast$) \\
15{,}296 & 0.73 & 266 (12.3k) & 375 (8.2k) & 672 (0) & 562 (0$^\ast$) \\
16{,}720 & 0.95 & 453 (12.3k) & 625 (8.2k) & 922 (0) & 734 (0$^\ast$) \\
20{,}225 & 1.00 & 296 (16.4k) & 282 (16.4k) & 282 (16.4k) & 875 (0$^\ast$) \\
24{,}063 & 1.14 & 297 (20.5k) & 422 (16.4k) & 359 (16.4k) & 1{,}016 (0$^\ast$) \\
31{,}999 & 1.47 & 328 (28.7k) & 437 (24.6k) & 750 (16.4k) & 1{,}359 (0$^\ast$) \\
\bottomrule
\end{tabular}
\caption{GLM-5.3-Flash follow-up (q2) latency (median of five pairs) and reused prefix tokens across chunked-prefill sizes on calibrated 25-agent prompts. $^\ast$At chunk 32768, prompts under 32k fall within a single chunk boundary and reuse zero cached prefix tokens.}
\label{tab:supp-chunk}
\end{table}

\paragraph{Control-stack co-design: why compact Jev overtakes live chat in Raid-10.}
Single-factor sweeps on recorded frames (\cref{tab:supp-latency-factors}) verify that Jev's live Raid advantage comes from co-designed prompt projection, KV prefix reuse, and zero-token scoring rather than raw single-call endpoint speed.
On identical flushed-cache single questions, Jev matches non-reasoning chat (0.59 vs.\ 0.64\,s at 10 agents; 0.67 vs.\ 0.73\,s at 25 agents) and leads low-effort reasoning chat by 0.3--0.5\,s while guaranteeing schema-valid actions without format retries.
Scaling candidate options from 2 to 26 leaves latency flat (1.70--1.72\,s) because single-pass scoring evaluates one answer token position, whereas chaining 1 to 3 questions adds ${\sim}0.3$\,s per step via incremental prefill (0.63 to 0.89 to 1.16\,s at Raid-10).
In closed-loop 10-agent Anub'Rekhan, Jev's projected state trims first-question prompts by 24--27\% relative to full-state chat (11.4k vs.\ 14.2k tokens on GLM; 11.7k vs.\ 14.8k on DS-V4), answers follow-up steps in 0.27--0.38\,s via prefix reuse, and eliminates chat's 36--49 autoregressive output tokens per step, cutting live stale discards from 17--26\% in chat to 2.4\% in GLM Jev (2.5\%, or 614/24{,}694 decisions, across all five bosses).

\paragraph{Prompt length times concurrency governs 25-agent scaling.}
Concurrency sweeps in \cref{tab:supp-latency-factors} isolate why 10-agent serving stays within the 3\,s staleness gate while 25-agent serving crosses it.
At 10-agent prompt lengths (8--9.5k tokens), 10 concurrent chains on a single endpoint miss the 3\,s deadline in 0\% of decisions with cached prefixes versus 58\% cold, matching the 2.4\% formal stale rate.
On full 29--36k Raid-25 prompts, 25 simultaneous cold chains on one endpoint lift median chain latency from 2.37\,s solo to 31.57\,s, reduced to 5.47\,s with prefix caching.
At the formal five-replica Raid-25 operating point (25 seats routed five per replica across five replicas; first-question median 14.2k tokens, range 12.6--15.2k), fresh live-combat frames take 6.1\,s at the median with 25/25 decision chains exceeding 3\,s, matching the 93\% formal stale rate (\cref{tab:supp-server-metrics}): cold state changes leave at most the 1.3k shared rule header cached on 20/25 seats, incurring 336\,ms p50 / 1.37\,s p95 scheduler queueing and 1.01\,s p50 / 1.80\,s p95 uncached prefill per request (Round~1), whereas replaying static frames (Rounds~2--4) drops queueing below 1\,ms, prefill to 0.20--0.31\,s, and full chains to 1.6--2.2\,s.

\begin{table}[H]
\centering
\scriptsize
\setlength{\tabcolsep}{4pt}
\begin{tabular}{@{}llll@{}}
\toprule
Controlled factor & Input regime (tokens) & Factor levels & Median latency (s) \\
\midrule
Candidates per question & Raid-25 frame (35k) & 2 / 8 / 26 options & 1.70 / 1.72 / 1.72 \\
Questions per decision & Raid-10 frame (9.5k) & 1 / 2 / 3 questions & 0.63 / 0.89 / 1.16 \\
 & Raid-25 frame (35.6k) & 1 / 2 / 3 questions & 1.72 / 2.05 / 2.34 \\
Concurrent chains, cold & Raid-10 (8--9.5k) & 1 / 10 / 25 concurrent & 1.27 / 6.66 / 9.46 \\
 & Raid-25 (29--36k) & 1 / 10 / 25 concurrent & 2.37 / 12.93 / 31.57 \\
Concurrent chains, cached & Raid-10 (8--9.5k) & 1 / 10 / 25 concurrent & 1.08 / 2.39 / 4.00 \\
 & Raid-25 (29--36k) & 1 / 10 / 25 concurrent & 1.04 / 3.20 / 5.47 \\
\midrule
Single question (flushed cache) & Platformer (2.1--3.7k) & Jev / chat (off) / chat (low) & 0.25 / 0.29 / 0.78 \\
 & Raid-10 (8.4--9.5k) & Jev / chat (off) / chat (low) & 0.59 / 0.64 / 1.05 \\
 & Raid-25 (14.0--14.9k) & Jev / chat (off) / chat (low) & 0.67 / 0.73 / 1.01 \\
\bottomrule
\end{tabular}
\caption{Single-factor GLM-5.3-Flash HTTP request replays at chunk size 8192. Concurrent rows report batch medians over 2/20/50 chains; single-question rows flush the prefix cache before each call.}
\label{tab:supp-latency-factors}
\end{table}

\begin{table}[H]\centering\scriptsize\setlength{\tabcolsep}{5pt}
\begin{tabular}{@{}lrrrrr@{}}
\toprule
Replay round & Requests & Queue p50 (ms) & Queue p95 (ms) & Prefill p50 (ms) & Prefill p95 (ms) \\
\midrule
1 (fresh combat state) & 58 & 335.8 & 1369.0 & 1011.6 & 1796.0 \\
2 (static frame repeat) & 57 & 0.8 & 1.1 & 308.2 & 633.2 \\
3 (static frame repeat) & 56 & 0.8 & 1.4 & 197.2 & 507.2 \\
4 (static frame repeat) & 56 & 0.8 & 1.0 & 207.5 & 497.2 \\
\midrule
All rounds & 227 & 0.8 & 1178.7 & 365.5 & 1354.3 \\
\bottomrule
\end{tabular}
\caption{Server-side queueing and prefill breakdown across five replicas (five seats per replica) on a recorded 25-agent GLM J-RT combat frame.}\label{tab:supp-server-metrics}\end{table}

\section{Complete results}
\label{sec:supp-results}

\subsection*{Platformer}
\begin{figure}[H]
\centering
\includegraphics[width=0.72\columnwidth]{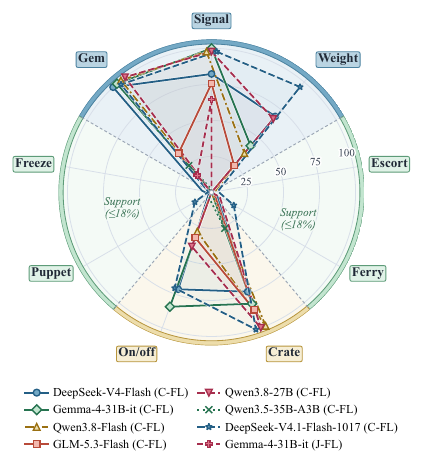}
\caption{\textbf{Per-model success per mechanism} (\%) across the seven C-FL$^r$ grids (labeled C-FL in legend) and top J-FL cell (Gemma). Shaded sectors denote relay, synchrony, and support groups, complementing \cref*{fig:mechanisms}.}
\label{fig:supp-mechanisms-radar}
\end{figure}

\Cref{tab:supp_platformer_full} reports episode clear counts and 95\% Wilson confidence intervals across all 31 grids, \cref{tab:supp-jfl-groups} breaks down J-FL by mechanism group, and \cref{tab:supp_mech_by_model_N} provides the complete $31 \times 9 \times 3$ breakdown across every model, cell, mechanism, and team size, complemented by the per-model radar profiles in \cref{fig:supp-mechanisms-radar}. Group rates in \cref*{tab:leaderboard-platformer} use group denominators: relay (\emph{signal}, \emph{weight}, \emph{gem}; $n{=}135$), synchrony (\emph{crate}, \emph{on/off}; $n{=}90$), and support (\emph{escort}, \emph{ferry}, \emph{puppet}, \emph{freeze}; $n{=}180$). Across all seven models, reasoning paused chat ($\text{C-FL}^r$) solves relay and synchrony reliably (up to 97.0\% and 85.6\% on DS-V4.1), whereas removing the pause ($\text{C-RT}^r$) or disabling deliberation ($\text{J-FL}$, $\text{C-RT}$, $\text{J-RT}$) collapses non-signal clears toward zero.
\begin{table}[H]
\centering
\scriptsize
\setlength{\tabcolsep}{6pt}
\begin{tabular}{@{}llrrr@{}}
\toprule
Model & Cell & Successes & Rate (\%) & 95\% Wilson CI \\
\midrule
DS-V4 & J-RT & 0/405 & 0.0 & 0.0--0.9 \\
DS-V4 & C-RT & 1/405 & 0.2 & 0.0--1.4 \\
DS-V4 & J-FL & 0/405 & 0.0 & 0.0--0.9 \\
DS-V4 & C-FL$^r$ & 184/405 & 45.4 & 40.6--50.3 \\
DS-V4 & C-RT$^r$ & 0/405 & 0.0 & 0.0--0.9 \\
\midrule
GLM & J-RT & 2/405 & 0.5 & 0.1--1.8 \\
GLM & C-RT & 9/405 & 2.2 & 1.2--4.2 \\
GLM & J-FL & 3/405 & 0.7 & 0.3--2.2 \\
GLM & C-FL$^r$ & 116/405 & 28.6 & 24.5--33.2 \\
GLM & C-RT$^r$ & 12/405 & 3.0 & 1.7--5.1 \\
\midrule
Q-Flash & J-RT & 4/405 & 1.0 & 0.4--2.5 \\
Q-Flash & C-RT & 14/405 & 3.5 & 2.1--5.7 \\
Q-Flash & J-FL & 17/405 & 4.2 & 2.6--6.6 \\
Q-Flash & C-FL$^r$ & 164/405 & 40.5 & 35.8--45.3 \\
Q-Flash & C-RT$^r$ & 0/405 & 0.0 & 0.0--0.9 \\
\midrule
Q-27B & J-RT & 5/405 & 1.2 & 0.5--2.9 \\
Q-27B & C-RT & 2/405 & 0.5 & 0.1--1.8 \\
Q-27B & J-FL & 18/405 & 4.4 & 2.8--6.9 \\
Q-27B & C-FL$^r$ & 185/405 & 45.7 & 40.9--50.5 \\
\midrule
Q-35B & J-RT & 0/405 & 0.0 & 0.0--0.9 \\
Q-35B & C-RT & 4/405 & 1.0 & 0.4--2.5 \\
Q-35B & J-FL & 0/405 & 0.0 & 0.0--0.9 \\
Q-35B & C-FL$^r$ & 26/405 & 6.4 & 4.4--9.2 \\
\midrule
Gemma & J-RT & 0/405 & 0.0 & 0.0--0.9 \\
Gemma & C-RT & 0/405 & 0.0 & 0.0--0.9 \\
Gemma & J-FL & 36/405 & 8.9 & 6.5--12.1 \\
Gemma & C-FL$^r$ & 184/405 & 45.4 & 40.6--50.3 \\
\midrule
DS-V4.1 & J-RT & 1/405 & 0.2 & 0.0--1.4 \\
DS-V4.1 & C-RT & 2/405 & 0.5 & 0.1--1.8 \\
DS-V4.1 & J-FL & 13/405 & 3.2 & 1.9--5.4 \\
DS-V4.1 & C-FL$^r$ & 225/405 & 55.6 & 50.7--60.3 \\
\bottomrule
\end{tabular}
\caption{Platformer episode clears and 95\% Wilson confidence intervals across all 31 open-weight grids (405 logical instances per grid: 135 paired levels $\times$ three repeats).}
\label{tab:supp_platformer_full}
\end{table}

\begin{table}[H]
\centering
\small
\begin{tabular}{@{}lccc@{}}
\toprule
Model & Relay & Sync. & Support \\
\midrule
DS-V4 & 0.0 & 0.0 & 0.0 \\
GLM & 2.2 & 0.0 & 0.0 \\
Q-Flash & 12.6 & 0.0 & 0.0 \\
Q-27B & 13.3 & 0.0 & 0.0 \\
Q-35B & 0.0 & 0.0 & 0.0 \\
Gemma & \textbf{26.7} & 0.0 & 0.0 \\
DS-V4.1 & 9.6 & 0.0 & 0.0 \\
\bottomrule
\end{tabular}
\caption{Platformer J-FL success by mechanism group (\%), complementing the C-FL$^r$ group breakdown in Table~\ref*{tab:leaderboard-platformer}. All J-FL clears come from relay levels via $N{=}2$ local lookup and retries.}
\label{tab:supp-jfl-groups}
\end{table}

\begin{table}[H]
\centering
\scriptsize
\setlength{\tabcolsep}{3.4pt}
\begin{tabular}{@{}llccccccccc@{}}
\toprule
 & & \multicolumn{3}{c}{Relay} & \multicolumn{2}{c}{Synchrony} & \multicolumn{4}{c}{Support} \\
\cmidrule(lr){3-5}\cmidrule(lr){6-7}\cmidrule(l){8-11}
Model & Cell & Signal & Weight & Gem & Crate & On/off & Escort & Ferry & Puppet & Freeze \\
\midrule
DS-V4 & J-RT & {\color{gray}0/0/0} & {\color{gray}0/0/0} & {\color{gray}0/0/0} & {\color{gray}0/0/0} & {\color{gray}0/0/0} & {\color{gray}0/0/0} & {\color{gray}0/0/0} & {\color{gray}0/0/0} & {\color{gray}0/0/0} \\
DS-V4 & C-RT & {\color{gray}0/0/0} & {\color{gray}0/0/0} & 1/0/0 & {\color{gray}0/0/0} & {\color{gray}0/0/0} & {\color{gray}0/0/0} & {\color{gray}0/0/0} & {\color{gray}0/0/0} & {\color{gray}0/0/0} \\
DS-V4 & J-FL & {\color{gray}0/0/0} & {\color{gray}0/0/0} & {\color{gray}0/0/0} & {\color{gray}0/0/0} & {\color{gray}0/0/0} & {\color{gray}0/0/0} & {\color{gray}0/0/0} & {\color{gray}0/0/0} & {\color{gray}0/0/0} \\
DS-V4 & C-FL$^r$ & \textbf{15/12/10} & \textbf{15/14/2} & \textbf{15/15/15} & \textbf{13/10/10} & \textbf{13/10/9} & {\color{gray}0/0/0} & 2/0/0 & 1/0/0 & 3/0/0 \\
DS-V4 & C-RT$^r$ & {\color{gray}0/0/0} & {\color{gray}0/0/0} & {\color{gray}0/0/0} & {\color{gray}0/0/0} & {\color{gray}0/0/0} & {\color{gray}0/0/0} & {\color{gray}0/0/0} & {\color{gray}0/0/0} & {\color{gray}0/0/0} \\
\midrule
GLM & J-RT & 2/0/0 & {\color{gray}0/0/0} & {\color{gray}0/0/0} & {\color{gray}0/0/0} & {\color{gray}0/0/0} & {\color{gray}0/0/0} & {\color{gray}0/0/0} & {\color{gray}0/0/0} & {\color{gray}0/0/0} \\
GLM & C-RT & 7/1/0 & {\color{gray}0/0/0} & 1/0/0 & {\color{gray}0/0/0} & {\color{gray}0/0/0} & {\color{gray}0/0/0} & {\color{gray}0/0/0} & {\color{gray}0/0/0} & {\color{gray}0/0/0} \\
GLM & J-FL & 0/1/2 & {\color{gray}0/0/0} & {\color{gray}0/0/0} & {\color{gray}0/0/0} & {\color{gray}0/0/0} & {\color{gray}0/0/0} & {\color{gray}0/0/0} & {\color{gray}0/0/0} & {\color{gray}0/0/0} \\
GLM & C-FL$^r$ & \textbf{14/12/8} & 8/3/0 & 14/2/0 & \textbf{15/10/14} & 10/3/2 & {\color{gray}0/0/0} & 1/0/0 & {\color{gray}0/0/0} & {\color{gray}0/0/0} \\
GLM & C-RT$^r$ & {\color{gray}0/0/0} & {\color{gray}0/0/0} & 8/0/0 & {\color{gray}0/0/0} & 4/0/0 & {\color{gray}0/0/0} & {\color{gray}0/0/0} & {\color{gray}0/0/0} & {\color{gray}0/0/0} \\
\midrule
Q-Flash & J-RT & 2/0/0 & {\color{gray}0/0/0} & 2/0/0 & {\color{gray}0/0/0} & {\color{gray}0/0/0} & {\color{gray}0/0/0} & {\color{gray}0/0/0} & {\color{gray}0/0/0} & {\color{gray}0/0/0} \\
Q-Flash & C-RT & 5/5/2 & {\color{gray}0/0/0} & 2/0/0 & {\color{gray}0/0/0} & {\color{gray}0/0/0} & {\color{gray}0/0/0} & {\color{gray}0/0/0} & {\color{gray}0/0/0} & {\color{gray}0/0/0} \\
Q-Flash & J-FL & 8/8/1 & {\color{gray}0/0/0} & {\color{gray}0/0/0} & {\color{gray}0/0/0} & {\color{gray}0/0/0} & {\color{gray}0/0/0} & {\color{gray}0/0/0} & {\color{gray}0/0/0} & {\color{gray}0/0/0} \\
Q-Flash & C-FL$^r$ & \textbf{15/15/14} & 9/7/0 & \textbf{15/15/15} & \textbf{15/15/15} & 8/5/0 & 1/0/0 & {\color{gray}0/0/0} & {\color{gray}0/0/0} & {\color{gray}0/0/0} \\
Q-Flash & C-RT$^r$ & {\color{gray}0/0/0} & {\color{gray}0/0/0} & {\color{gray}0/0/0} & {\color{gray}0/0/0} & {\color{gray}0/0/0} & {\color{gray}0/0/0} & {\color{gray}0/0/0} & {\color{gray}0/0/0} & {\color{gray}0/0/0} \\
\midrule
Q-27B & J-RT & 5/0/0 & {\color{gray}0/0/0} & {\color{gray}0/0/0} & {\color{gray}0/0/0} & {\color{gray}0/0/0} & {\color{gray}0/0/0} & {\color{gray}0/0/0} & {\color{gray}0/0/0} & {\color{gray}0/0/0} \\
Q-27B & C-RT & 1/0/0 & {\color{gray}0/0/0} & {\color{gray}0/0/0} & {\color{gray}0/0/0} & 0/1/0 & {\color{gray}0/0/0} & {\color{gray}0/0/0} & {\color{gray}0/0/0} & {\color{gray}0/0/0} \\
Q-27B & J-FL & 9/5/4 & {\color{gray}0/0/0} & {\color{gray}0/0/0} & {\color{gray}0/0/0} & {\color{gray}0/0/0} & {\color{gray}0/0/0} & {\color{gray}0/0/0} & {\color{gray}0/0/0} & {\color{gray}0/0/0} \\
Q-27B & C-FL$^r$ & \textbf{15/15/14} & \textbf{15/12/3} & \textbf{15/15/15} & \textbf{15/15/15} & 9/7/2 & {\color{gray}0/0/0} & 3/0/0 & {\color{gray}0/0/0} & {\color{gray}0/0/0} \\
\midrule
Q-35B & J-RT & {\color{gray}0/0/0} & {\color{gray}0/0/0} & {\color{gray}0/0/0} & {\color{gray}0/0/0} & {\color{gray}0/0/0} & {\color{gray}0/0/0} & {\color{gray}0/0/0} & {\color{gray}0/0/0} & {\color{gray}0/0/0} \\
Q-35B & C-RT & 0/2/2 & {\color{gray}0/0/0} & {\color{gray}0/0/0} & {\color{gray}0/0/0} & {\color{gray}0/0/0} & {\color{gray}0/0/0} & {\color{gray}0/0/0} & {\color{gray}0/0/0} & {\color{gray}0/0/0} \\
Q-35B & J-FL & {\color{gray}0/0/0} & {\color{gray}0/0/0} & {\color{gray}0/0/0} & {\color{gray}0/0/0} & {\color{gray}0/0/0} & {\color{gray}0/0/0} & {\color{gray}0/0/0} & {\color{gray}0/0/0} & {\color{gray}0/0/0} \\
Q-35B & C-FL$^r$ & 1/0/0 & {\color{gray}0/0/0} & 11/0/0 & 5/3/4 & 1/1/0 & {\color{gray}0/0/0} & {\color{gray}0/0/0} & {\color{gray}0/0/0} & {\color{gray}0/0/0} \\
\midrule
Gemma & J-RT & {\color{gray}0/0/0} & {\color{gray}0/0/0} & {\color{gray}0/0/0} & {\color{gray}0/0/0} & {\color{gray}0/0/0} & {\color{gray}0/0/0} & {\color{gray}0/0/0} & {\color{gray}0/0/0} & {\color{gray}0/0/0} \\
Gemma & C-RT & {\color{gray}0/0/0} & {\color{gray}0/0/0} & {\color{gray}0/0/0} & {\color{gray}0/0/0} & {\color{gray}0/0/0} & {\color{gray}0/0/0} & {\color{gray}0/0/0} & {\color{gray}0/0/0} & {\color{gray}0/0/0} \\
Gemma & J-FL & 10/9/10 & {\color{gray}0/0/0} & 7/0/0 & {\color{gray}0/0/0} & {\color{gray}0/0/0} & {\color{gray}0/0/0} & {\color{gray}0/0/0} & {\color{gray}0/0/0} & {\color{gray}0/0/0} \\
Gemma & C-FL$^r$ & \textbf{15/15/15} & 10/9/0 & \textbf{15/15/15} & \textbf{15/7/15} & \textbf{15/13/10} & {\color{gray}0/0/0} & {\color{gray}0/0/0} & {\color{gray}0/0/0} & {\color{gray}0/0/0} \\
\midrule
DS-V4.1 & J-RT & 1/0/0 & {\color{gray}0/0/0} & {\color{gray}0/0/0} & {\color{gray}0/0/0} & {\color{gray}0/0/0} & {\color{gray}0/0/0} & {\color{gray}0/0/0} & {\color{gray}0/0/0} & {\color{gray}0/0/0} \\
DS-V4.1 & C-RT & 0/1/0 & {\color{gray}0/0/0} & 1/0/0 & {\color{gray}0/0/0} & {\color{gray}0/0/0} & {\color{gray}0/0/0} & {\color{gray}0/0/0} & {\color{gray}0/0/0} & {\color{gray}0/0/0} \\
DS-V4.1 & J-FL & 5/0/8 & {\color{gray}0/0/0} & {\color{gray}0/0/0} & {\color{gray}0/0/0} & {\color{gray}0/0/0} & {\color{gray}0/0/0} & {\color{gray}0/0/0} & {\color{gray}0/0/0} & {\color{gray}0/0/0} \\
DS-V4.1 & C-FL$^r$ & \textbf{15/15/14} & \textbf{14/15/14} & \textbf{15/15/14} & \textbf{15/15/15} & \textbf{14/11/7} & 1/1/0 & 8/0/0 & 5/1/0 & 0/1/0 \\
\bottomrule
\end{tabular}
\caption{Complete Platformer clears ($N{=}2/3/4$, each out of 15 instances across five seeds $\times$ three repeats) across all 31 open-weight grids and nine mechanisms (12{,}555 episodes total). Bold highlights cells clearing $\ge$30/45 instances across $N$.}
\label{tab:supp_mech_by_model_N}
\end{table}

\paragraph{Team size.}
\Cref{tab:team-size} pools the seven C-FL$^r$ grids by mechanism and team size (105 episodes per entry). Overall success declines monotonically from 47.5\% ($N{=}2$) to 36.9\% ($N{=}3$) to 30.3\% ($N{=}4$), including on constant-workload \emph{signal} (85.7\% $\to$ 80.0\% $\to$ 71.4\%) and \emph{on/off} (66.7\% $\to$ 47.6\% $\to$ 28.6\%), isolating multi-agent coordination overhead from physical task length.
\begin{table}[H]
\centering
\small
\setlength{\tabcolsep}{5pt}
\begin{tabular}{@{}lccc@{}}
\toprule
Mechanism & $N{=}2$ & $N{=}3$ & $N{=}4$ \\
\midrule
Signal$^\ast$ & 90 (85.7) & 84 (80.0) & 75 (71.4) \\
Weight & 71 (67.6) & 60 (57.1) & 19 (18.1) \\
Gem & 100 (95.2) & 77 (73.3) & 74 (70.5) \\
\midrule
Crate & 93 (88.6) & 75 (71.4) & 88 (83.8) \\
On/off$^\ast$ & 70 (66.7) & 50 (47.6) & 30 (28.6) \\
\midrule
Escort & 2 (1.9) & 1 (1.0) & 0 (0.0) \\
Ferry & 14 (13.3) & 0 (0.0) & 0 (0.0) \\
Puppet & 6 (5.7) & 1 (1.0) & 0 (0.0) \\
Freeze & 3 (2.9) & 1 (1.0) & 0 (0.0) \\
\midrule
All & 449 (47.5) & 349 (36.9) & 286 (30.3) \\
\bottomrule
\end{tabular}
\caption{Platformer clears (\%) by team size pooled over all seven C-FL$^r$ grids (105 instances per mechanism cell, 945 per column). $^\ast$Constant puzzle geometry and reference solution time across $N$.}
\label{tab:team-size}
\end{table}

\paragraph{Matched single-factor ablations.}
\Cref{tab:supp_matched} reports exact discordant-pair counts and two-sided McNemar $p$-values for all single-factor Platformer interventions. Clock ablations pair formal FL and RT grids directly; reasoning, vocabulary, and message-muting ablations run matched control and ablated arms on identical levels, seeds, and repeats under fixed serving conditions.
On \emph{signal}, restricting paused reasoning chat to the fixed Jev vocabulary preserves solo local-table accuracy at $N{=}2$ on DS-V4 (15/15 free text vs.\ 13/15 restricted) yet collapses split-clue first-pull accuracy at $N{=}3,4$ from 28/30 (14/15 at $N{=}3$, 14/15 at $N{=}4$) to 7/30 (4/15 and 3/15), and cuts GLM at $N{=}3,4$ from 11/30 correct first pulls (29/30 with a pull; 20/30 clears) to 0/30 (2/30 with a pull; 0/30 clears).
Muting Jev messages altogether drops Q-Flash J-FL clears from 14/45 to 0/45 ($p{=}1.2{\times}10^{-4}$) and eliminates all split-clue pulls on Q-27B (0/30) while Gemma continues blind lever guessing (20/45), demonstrating that fixed tokens synchronize commit timing rather than conveying cross-room codes.
\begin{table}[H]
\centering
\scriptsize
\setlength{\tabcolsep}{4pt}
\begin{tabular}{@{}lp{5.4cm}rrrrrr@{}}
\toprule
Model & Single-factor contrast & Pairs & Control & Ablated & Only ctrl. & Only abl. & $p$ \\
\midrule
\multicolumn{8}{@{}l}{\emph{Clock: fixed 0.5\,s $\to$ real time, reasoning chat (all mechanisms)}} \\
DS-V4 & C-FL$^r$ $\to$ C-RT$^r$ & 405 & 184 & 0 & 184 & 0 & $8.2{\times}10^{-56}$ \\
Q-Flash & C-FL$^r$ $\to$ C-RT$^r$ & 405 & 164 & 0 & 164 & 0 & $8.6{\times}10^{-50}$ \\
GLM & C-FL$^r$ $\to$ C-RT$^r$ & 405 & 116 & 12 & 106 & 2 & $3.6{\times}10^{-29}$ \\
\midrule
\multicolumn{8}{@{}l}{\emph{Clock: fixed 0.5\,s $\to$ real time, Jev (all mechanisms)}} \\
Gemma & J-FL $\to$ J-RT & 405 & 36 & 0 & 36 & 0 & $2.9{\times}10^{-11}$ \\
Q-27B & J-FL $\to$ J-RT & 405 & 18 & 5 & 13 & 0 & $2.4{\times}10^{-4}$ \\
Q-Flash & J-FL $\to$ J-RT & 405 & 17 & 4 & 15 & 2 & $2.3{\times}10^{-3}$ \\
DS-V4.1 & J-FL $\to$ J-RT & 405 & 13 & 1 & 12 & 0 & $4.9{\times}10^{-4}$ \\
GLM & J-FL $\to$ J-RT & 405 & 3 & 2 & 3 & 2 & 1.00 \\
DS-V4, Q-35B & J-FL $\to$ J-RT & 405 & 0 & 0 & 0 & 0 & 1.00 \\
\midrule
\multicolumn{8}{@{}l}{\emph{Reasoning: on $\to$ off (fixed 0.5\,s, free-text chat)}} \\
DS-V4 & C-FL$^r$ $\to$ C-FL & 90 & 52 & 2 & 50 & 0 & $1.8{\times}10^{-15}$ \\
GLM & C-FL$^r$ $\to$ C-FL & 90 & 33 & 7 & 29 & 3 & $2.6{\times}10^{-6}$ \\
\midrule
\multicolumn{8}{@{}l}{\emph{Channel: free text $\to$ fixed Jev vocabulary (fixed 0.5\,s, reasoning chat, signal)}} \\
DS-V4 & Episode clear (all $N$) & 45 & 43 & 26 & 17 & 0 & $1.5{\times}10^{-5}$ \\
GLM & Episode clear (all $N$) & 45 & 34 & 2 & 32 & 0 & $4.7{\times}10^{-10}$ \\
GLM & First pull ($N{=}3,4$) & 30 & 11 & 0 & 11 & 0 & $9.8{\times}10^{-4}$ \\
\midrule
\multicolumn{8}{@{}l}{\emph{Messages: Jev vocabulary $\to$ muted (fixed 0.5\,s, Jev, signal)}} \\
Q-Flash & J-FL $\to$ J-FL (no messages) & 45 & 14 & 0 & 14 & 0 & $1.2{\times}10^{-4}$ \\
\bottomrule
\end{tabular}
\caption{Matched single-factor Platformer comparisons complementing Table~\ref*{tab:ablation}. Each pair shares exact level, seed, and repeat; ``Only'' columns report discordant pairs and $p$ gives the exact two-sided McNemar test.}
\label{tab:supp_matched}
\end{table}

\subsection*{Raid}
\begin{figure}[H]
\centering
\includegraphics[width=0.95\columnwidth]{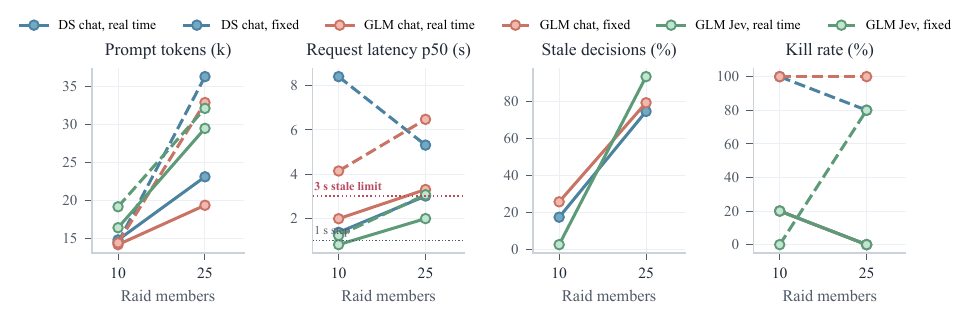}
\caption{\textbf{Roster scaling acts through concurrent serving time.} Expanding Anub'Rekhan from 10 to 25 agents inflates prompt length and pushes live decision latency past the 3\,s staleness gate across all boss-solving configurations (Table~\ref*{tab:raid25}).}
\label{fig:raid-size}
\end{figure}

\Cref{tab:supp_raid10_by_boss} details 10-agent kills across all five Naxxramas bosses. Across the six matched four-cell models, the compact Jev stack overtakes full-state chat in real time (35/150 vs.\ 26/150 kills, 23.3\% vs.\ 17.3\%) despite chat receiving a looser 5\,s staleness window on 95/150 runs (with Q-27B C-RT scoring 0/20 at 5\,s and 0/5 at 3\,s).
Scaling Anub'Rekhan from 10 to 25 agents (\cref{fig:raid-size,tab:supp_raid25_cells}) separates capability from concurrent serving load: DS-V4 Jev scores 0/5 already at the paused anchor (J-FL), whereas all three boss-solving 25-agent configurations (DS-V4 C, GLM C, and GLM J; 13/15 paused kills combined) cross the 3\,s deadline live with median decision ages of 4.1--5.2\,s (p95 6.3--12.2\,s) and 74.4--93.2\% stale discards, reducing live kills to 0/15.
Across Raid-10 bosses (\cref{tab:supp-raid-timing,tab:supp-raid-age-decisions}), the server maintains a $\ge$0.9994 real-time clock ratio while Jev holds p50 decision age at 2.0\,s and p95 at 3.0--3.1\,s versus 4.0--5.0\,s p95 for chat.
\begin{table}[H]
\centering
\scriptsize
\setlength{\tabcolsep}{4pt}
\begin{tabular}{@{}llrrrrrr@{}}
\toprule
Model & Cell & Anub'Rekhan & Gluth & Maexxna & Loatheb & Sapphiron & All \\
\midrule
DS-V4 & J-RT & 0/5 & 2/5 & 0/5 & 1/5 & 0/5 & 3/25 \\
DS-V4 & C-RT & 1/5 & 0/5 & 4/5 & 4/5 & 0/5 & 9/25 \\
DS-V4 & J-FL & 1/5 & 3/5 & 5/5 & 0/5 & 0/5 & 9/25 \\
DS-V4 & C-FL & 5/5 & 5/5 & 5/5 & 5/5 & 0/5 & 20/25 \\
\midrule
GLM & J-RT & 1/5 & 5/5 & 3/5 & 2/5 & 0/5 & 11/25 \\
GLM & C-RT & 1/5 & 1/5 & 2/5 & 4/5 & 0/5 & 8/25 \\
GLM & J-FL & 0/5 & 4/5 & 3/5 & 3/5 & 0/5 & 10/25 \\
GLM & C-FL & 5/5 & 5/5 & 5/5 & 4/5 & 0/5 & 19/25 \\
\midrule
Q-Flash & J-RT & 0/5 & 0/5 & 0/5 & 0/5 & 0/5 & 0/25 \\
Q-Flash & C-RT & 0/5 & 0/5 & 4/5 & 3/5 & 0/5 & 7/25 \\
Q-Flash & J-FL & 1/5 & 1/5 & 0/5 & 0/5 & 0/5 & 2/25 \\
Q-Flash & C-FL & 4/5 & 4/5 & 5/5 & 5/5 & 0/5 & 18/25 \\
\midrule
Q-27B & J-RT & 0/5 & 0/5 & 1/5 & 5/5 & 0/5 & 6/25 \\
Q-27B & C-RT & 0/5 & 0/5 & 0/5 & 0/5 & 0/5 & 0/25 \\
Q-27B & J-FL & 4/5 & 5/5 & 5/5 & 4/5 & 0/5 & 18/25 \\
Q-27B & C-FL & 2/5 & 5/5 & 4/5 & 5/5 & 0/5 & 16/25 \\
\midrule
Q-35B & J-RT & 2/5 & 5/5 & 5/5 & 3/5 & 0/5 & 15/25 \\
Q-35B & C-RT & 0/5 & 0/5 & 1/5 & 0/5 & 0/5 & 1/25 \\
Q-35B & J-FL & 1/5 & 4/5 & 3/5 & 3/5 & 0/5 & 11/25 \\
Q-35B & C-FL & 0/5 & 4/5 & 3/5 & 1/5 & 0/5 & 8/25 \\
\midrule
Gemma & J-RT & 0/5 & 0/5 & 0/5 & 0/5 & 0/5 & 0/25 \\
Gemma & C-RT & 0/5 & 0/5 & 0/5 & 1/5 & 0/5 & 1/25 \\
Gemma & J-FL & 5/5 & 5/5 & 5/5 & 4/5 & 0/5 & 19/25 \\
Gemma & C-FL & 5/5 & 5/5 & 5/5 & 2/5 & 0/5 & 17/25 \\
\midrule
DS-V4.1 & C-FL & 4/5 & 5/5 & 5/5 & 5/5 & 0/5 & 19/25 \\
\bottomrule
\end{tabular}
\caption{Raid-10 kills per boss (five repeats per boss; 600 encounters across the six four-cell models plus 25 for DS-V4.1 C-FL, totaling 625 scored encounters).}
\label{tab:supp_raid10_by_boss}
\end{table}

\begin{table}[H]\centering\scriptsize\setlength{\tabcolsep}{5pt}
\begin{tabular}{@{}llrrrrr@{}}
\toprule
Model & Cell & Kills & Tokens (k) & Latency p50/p95 (s) & Age p50/p95 (s) & Stale (\%) \\
\midrule
DS-V4 & C-FL & 4/5 & 36.3 & 5.3 / 8.0 & -- & -- \\
DS-V4 & J-FL & 0/5 & 25.0 & 1.7 / 3.6 & 2.2 / 4.1 & -- \\
DS-V4 & C-RT & 0/5 & 23.1 & 3.0 / 4.7 & 4.1 / 6.3 & 74.4 \\
DS-V4 & J-RT & 0/5 & 24.1 & 1.1 / 2.3 & 2.1 / 5.0 & 18.6 \\
\midrule
GLM & C-FL & 5/5 & 32.9 & 6.5 / 8.7 & -- & -- \\
GLM & J-FL & 4/5 & 32.1 & 3.1 / 6.1 & 4.7 / 7.0 & -- \\
GLM & C-RT & 0/5 & 19.3 & 3.3 / 6.0 & 5.0 / 9.2 & 79.1 \\
GLM & J-RT & 0/5 & 29.5 & 2.0 / 7.5 & 5.2 / 12.2 & 93.2 \\
\bottomrule
\end{tabular}
\caption{Raid-25 Anub'Rekhan latency and decision-age tails (five scored encounters per cell, extending \cref*{tab:raid25}). All three boss-solving paused cells (DS-V4 C, GLM C, and GLM J; 13/15 kills) exceed the 3\,s live staleness gate at 4.1--5.2\,s median age (74.4--93.2\% stale discards), whereas DS-V4 Jev scores 0/5 already when paused.}\label{tab:supp_raid25_cells}\end{table}

\paragraph{Raid-10 decision age and simulated-to-wall clock fidelity.}
\Cref{tab:supp-raid-timing} summarizes decision age (across all age-logged decisions, applied or discarded) and the simulated-to-wall clock ratio across all real-time Raid-10 encounters of the six four-cell models. Every boss holds a $\ge$0.9994 median real-time ratio, verifying strict $1\times$ live execution, while Jev keeps p50 decision age at 2.0\,s and p95 at 3.0--3.1\,s versus 4.0--5.0\,s p95 for chat.
\begin{table}[H]
\centering
\scriptsize
\setlength{\tabcolsep}{5pt}
\begin{tabular}{@{}llrrr@{}}
\toprule
Boss & Cell & Age p50 (s) & Age p95 (s) & Real-time clock ratio \\
\midrule
Anub'Rekhan & C-RT & 3.0 & 5.0 & 0.9996 \\
Anub'Rekhan & J-RT & 2.0 & 3.1 & 0.9997 \\
Gluth & C-RT & 3.0 & 5.0 & 0.9998 \\
Gluth & J-RT & 2.0 & 3.1 & 0.9998 \\
Maexxna & C-RT & 2.1 & 5.0 & 0.9997 \\
Maexxna & J-RT & 2.0 & 3.1 & 0.9997 \\
Loatheb & C-RT & 2.0 & 4.0 & 0.9999 \\
Loatheb & J-RT & 2.0 & 3.0 & 0.9998 \\
Sapphiron & C-RT & 2.0 & 5.0 & 0.9994 \\
Sapphiron & J-RT & 2.0 & 3.0 & 0.9995 \\
\bottomrule
\end{tabular}
\caption{Raid-10 decision age and simulated-to-wall clock ratio per boss across the six four-cell models (30 encounters per boss and interface; medians over encounters).}\label{tab:supp-raid-timing}
\end{table}

\begin{table}[H]
\centering
\scriptsize
\setlength{\tabcolsep}{5pt}
\begin{tabular}{@{}llrrrrrr@{}}
\toprule
Model & Cell & Encounters & Decisions & Age p50 (s) & Age p90 (s) & Age p95 (s) & Stale (\%) \\
\midrule
DS-V4 & C-RT & 5 & 2{,}518 & 3.0 & 4.0 & 5.0 & 17.2 \\
GLM & C-RT & 5 & 1{,}942 & 3.0 & 5.0 & 6.0 & 25.5 \\
GLM & J-RT & 5 & 5{,}093 & 2.0 & 3.0 & 3.0 & 2.4 \\
\bottomrule
\end{tabular}
\caption{Per-decision action age and stale-discard share under the 3\,s deadline on 10-agent Anub'Rekhan (five encounters per cell), contrasting compact Jev control against full-state chat.}
\label{tab:supp-raid-age-decisions}
\end{table}

\section{Signal audit}
\label{sec:supp-signal}

\paragraph{First-pull accuracy by mode.}
\Cref{tab:supp-firstpull} evaluates unconditional and committed first-pull accuracy on split-clue \emph{signal} levels ($N{=}3,4$) against the 30\% uniform random baseline. Only reasoning chat with open-ended free text decodes cross-room clues above chance (98/147 committed pulls, 66.7\%, $p{=}5.6{\times}10^{-20}$); disabling reasoning, switching to real time, or restricting chat to fixed tokens reduces first-pull accuracy to the 30\% chance floor.
\begin{table}[H]\centering\small\setlength{\tabcolsep}{5pt}
\begin{tabular}{@{}lrrrrr@{}}\toprule
Mode & Runs & With a pull & First pull correct & Rate among pulls & $p$ vs.\ 30\% \\\midrule
C-FL$^r$, free text (five models) & 150 & 147 & 98 & 66.7\% & $5.6{\times}10^{-20}$ \\
C-FL$^r$, fixed vocabulary (DS-V4, GLM) & 60 & 32 & 7 & 21.9\% & 0.89 \\
J-FL (six fast grids) & 180 & 63 & 22 & 34.9\% & 0.24 \\
C-RT, free text (six fast grids) & 180 & 36 & 11 & 30.6\% & 0.53 \\
J-RT (six fast grids) & 180 & 8 & 0 & 0.0\% & -- \\
\bottomrule\end{tabular}
\caption{First-pull accuracy on split-clue \emph{signal} levels ($N{=}3,4$); $p$ reports the one-sided exact binomial test against the 30\% uniform baseline. At $N{=}2$ (local lookup rules), reasoning chat lands 67/75 (89.3\%) first pulls.}\label{tab:supp-firstpull}\end{table}

\paragraph{Seat-aligned audit of Jev messages.}
Across all 135 formal J-FL \emph{signal} episodes on the three highest-clearing Jev models (Gemma, Q-27B, and Q-Flash), we aligned every code submission with the holder's \texttt{INT} press, its source observation, and all prior teammate tokens to audit whether the holder possessed the complete decoding rules (code table and manual) or only partial clues.
Offline reconstruction reproduces all 289 submissions (\cref{tab:supp-e1}): complete lookup rules appear exclusively at $N{=}2$, where the table and manual already reside in the holder's room, whereas 100\% of split-clue submissions at $N{=}3,4$ act on partial information—confirming that fixed tokens never transmit decodable cross-room clue sets.
\begin{table}[H]\centering\footnotesize\setlength{\tabcolsep}{5pt}
\begin{tabular}{@{}lccccc@{}}\toprule
Model & $N$ & Episode clears & No submission & Local table \& manual & Partial clues only \\\midrule
Gemma & 2 & 10/15 & 2/15 & 13 & 0 \\
Gemma & 3 & 9/15 & 1/15 & 0 & 14 \\
Gemma & 4 & 10/15 & 2/15 & 0 & 13 \\
\midrule
Q-27B & 2 & 9/15 & 6/15 & 9 & 0 \\
Q-27B & 3 & 5/15 & 9/15 & 0 & 6 \\
Q-27B & 4 & 4/15 & 9/15 & 0 & 6 \\
\midrule
Q-Flash & 2 & 8/15 & 6/15 & 9 & 0 \\
Q-Flash & 3 & 8/15 & 7/15 & 0 & 8 \\
Q-Flash & 4 & 1/15 & 9/15 & 0 & 6 \\
\midrule
Total & & 64/135 & 51/135 & 31 & 53 \\
\bottomrule\end{tabular}
\caption{Seat-aligned audit of all 135 J-FL \emph{signal} episodes (289 lever submissions) on Gemma, Q-27B, and Q-Flash: episode clears, runs without any lever pull, and whether the holder possessed the complete lookup rules (table and manual) or only partial clues at its first submission.}\label{tab:supp-e1}\end{table}

\section{Gated self-reflection on real-time communication}
\label{sec:supp-reflection}
\label{sec:reflection}
To test whether prompt-level adaptation can compress deliberation and messaging enough to survive live physics, we evaluate a gated self-reflection loop on live two-agent \emph{on/off} levels using GLM ($\text{C-RT}^r$, low-effort reasoning, free-text chat). After each six-episode training batch, the model proposes up to three trajectory-grounded edits to a concise team strategy, retaining an update only if it strictly improves clear rate on paired validation levels. Training (12 episodes) and validation (32 episodes, 16 pairs) use separate bridge-width variants distinct from the held-out benchmark levels.

Gated reflection discovers sound coordination heuristics—concise fixed-format callouts, immediate flip-order assignment to a single switch owner, environment-verified crossings, and staleness avoidance—yet clears 10/30 held-out test runs versus 7/30 for the zero-shot baseline (exact McNemar $p{=}0.58$). Removing the validation gate degrades clears to 1/15 as the model misinterprets late, state-rejected actions as intentional waiting. Prompt-level reflection thus recovers sensible communication conventions without overcoming multi-second inference latency, directly motivating the dual-channel architecture discussed in \cref*{sec:discussion}.

\section{Pre-pull planning pilot}
\label{sec:supp-planning}

Prior to standardizing shared encounter plans, we evaluated autonomous pre-pull tactical negotiation on Anub'Rekhan under a paused clock using a frontier proprietary model (GPT-6-luna), allowing every seat to propose, accept, or amend raid plans, verify buffs and positioning, and trigger unanimous ready checks (\cref{tab:planning}).
We score self-initiated consensus when all seats accept a single active plan and pass a unanimous ready check before pull. At 10 agents, seats submitted 11 initial proposals, converged without amendment on proposal~1 across two ready checks (1{,}306 calls, 76M input tokens), and defeated the boss. At 25 agents, local tactical edits repeatedly invalidated prior acceptances and reopened unanimous readiness across all 25 seats, cycling through 25--36 proposals and up to 38 ready checks, 3{,}787 calls, and 199M input tokens on preparation alone at 0/8 consensus. Attaching one verified shared plan per encounter removes this $O(N)$ consensus bottleneck so the benchmark isolates live multi-agent combat execution.
\begin{table}[H]
\centering
\footnotesize
\setlength{\tabcolsep}{6pt}
\begin{tabular}{@{}lcc@{}}
\toprule
Metric & 10 agents & 25 agents \\
\midrule
Self-initiated unanimous consensus & 1/1 & 0/8 \\
Tactical proposals submitted & 11 & 25--36 \\
Ready checks initiated & 2 & 1--38 \\
Preparation LLM calls & 1{,}306 & up to 3{,}787 \\
Preparation input tokens & 76M & up to 199M \\
\bottomrule
\end{tabular}
\caption{Autonomous pre-pull negotiation pilot with proprietary GPT-6-luna on Anub'Rekhan under a paused clock.}
\label{tab:planning}
\end{table}

\section{Proprietary solvability references}
\label{sec:supp-sol}
\label{sec:supp-proprietary}

\paragraph{Platformer.}
GPT-6.1 Sol evaluates each of the 135 paired levels once under the fixed 0.5\,s reasoning chat protocol (low effort), clearing \ceilingRate{} overall (77/135; 95\% Wilson CI 48.6--65.1\%): 42/45 (93.3\%) on relay, 28/30 (93.3\%) on synchrony, and 7/60 (11.7\%) on multi-stage support (\cref{tab:sol-mechanisms}).
Open-weight DS-V4.1 nearly matches this proprietary reference overall (55.6\% vs.\ 57.0\%) and surpasses it on relay (97.0\% vs.\ 93.3\%).
\begin{table}[H]\centering\footnotesize
\begin{tabular}{@{}lrrrr@{}}\toprule
Mechanism & $N=2$ & $N=3$ & $N=4$ & Total \\\midrule
Signal & 5/5 & 5/5 & 5/5 & 15/15 \\
Weight & 5/5 & 5/5 & 3/5 & 13/15 \\
Gem & 5/5 & 5/5 & 4/5 & 14/15 \\
\midrule
Crate & 5/5 & 5/5 & 5/5 & 15/15 \\
On/off & 4/5 & 5/5 & 4/5 & 13/15 \\
\midrule
Escort & 1/5 & 1/5 & 0/5 & 2/15 \\
Ferry & 0/5 & 0/5 & 0/5 & 0/15 \\
Puppet & 1/5 & 0/5 & 0/5 & 1/15 \\
Freeze & 4/5 & 0/5 & 0/5 & 4/15 \\
\midrule Total & 30/45 & 26/45 & 21/45 & 77/135 \\
\bottomrule\end{tabular}\caption{Proprietary GPT-6.1 Sol Platformer reference ($\text{C-FL}^r$, one repeat per level across 135 paired levels).}\label{tab:sol-mechanisms}\end{table}

\paragraph{Raid.}
Proprietary solvability checks ran Raid at low reasoning effort from the identical standardized pre-pull snapshots and shared plans (\cref{tab:supp-proprietary}).
GPT-6.1 Sol wins 28/28 paused 10-agent encounters across all five bosses—including 3D ice-block sheltering on Sapphiron—plus 8/8 on 10-agent Anub'Rekhan under the formal fixed 1\,s lockstep clock, while four proprietary models clear 25-agent Anub'Rekhan in 31/32 paused runs. Every evaluated Raid encounter and roster scale is thus verified solvable through \bench{}'s structured command and observation interface.
\begin{table}[H]
\centering
\footnotesize
\begin{tabular}{@{}llcc@{}}
\toprule
Model & Encounter & Clock & Kills \\
\midrule
GPT-6.1 Sol & Anub'Rekhan (10 agents) & paused & 8/8 \\
GPT-6.1 Sol & Loatheb, Gluth, Maexxna, Sapphiron (10 agents) & paused & 20/20 \\
GPT-6.1 Sol & Anub'Rekhan (10 agents) & fixed 1\,s & 8/8 \\
Claude Opus 5.5 & Anub'Rekhan (10 agents) & paused & 8/8 \\
Four proprietary models & Anub'Rekhan (25 agents) & paused & 31/32 \\
\bottomrule
\end{tabular}
\caption{Proprietary Raid solvability references, reported strictly separately from the open-weight evaluation matrix.}
\label{tab:supp-proprietary}
\end{table}

\section{Scoring protocol}
\label{sec:supp-migration}
\label{sec:supp-failures}
Every logical Platformer instance (mechanism, $N$, seed, repeat) and Raid encounter (boss, repeat) is scored exactly once by its first completed model outcome under the cell's protocol. Gameplay wipes, episode timeouts, staleness aborts, and exhausted schema corrections count as failures and are never replaced by subsequent runs. Transient serving interruptions are retried automatically under a fixed retry budget; the 10/12{,}555 DS-V4.1 chat episodes (five in C-RT and five in C-FL$^r$) that exhausted technical retries are conservatively scored zero and retained in the 405-instance denominator.

\section{Data release and licensing}
\label{sec:supp-release}

We release the Platformer physics and rendering engine, the Raid lockstep harness, AzerothCore server patches and build scripts, prompt builders, all 135 paired level specifications, deterministic Raid pre-pull snapshots, evaluation scripts, and all step-logged trajectories across the 12{,}555 Platformer episodes and 665 Raid encounters, including the accompanying \texttt{anc/prompts/} and \texttt{anc/plans/} artifacts.
The Raid server builds on open-source AzerothCore components redistributed under their respective licenses; proprietary World of Warcraft 3.3.5a client assets (maps and client databases) are not redistributed and are extracted locally from a user-supplied client.
All logged trajectories record synthetic simulator states and model inputs/outputs with no human subjects, released under the respective model licenses.

\end{document}